%% file: main_arxiv.tex
\documentclass[10pt,twocolumn,letterpaper]{article}
\usepackage[pagenumbers]{cvpr}      %

\input{preamble}

\definecolor{cvprblue}{rgb}{0.21,0.49,0.74}
\usepackage[pagebackref,breaklinks,colorlinks,allcolors=cvprblue]{hyperref}

\def\confName{CVPR}
\def\confYear{2027}

\title{CODaC: Controlling Objects, Dynamics and Cameras in Video Generation}

\author{Mukund Varma T\textsuperscript{\textnormal{1}}, Alex Trevithick\textsuperscript{\textnormal{2}}, Liyuan Zhu\textsuperscript{\textnormal{2, 3}}, Shalini De Mello\textsuperscript{\textnormal{2}}, Ravi Ramamoorthi\textsuperscript{\textnormal{1}}\\
\textsuperscript{\textnormal{1}}University of California San Diego, \textsuperscript{\textnormal{2}} NVIDIA, \textsuperscript{\textnormal{3}}Stanford University\\
{\tt\small \{tmukund, ravir\}@ucsd.edu, \{atrevithick, shalinig\}@nvidia.com, liyzhu@stanford.edu}\\
\tt\small \href{https://mukundvarmat.github.io/CODaC/}{mukundvarmat.github.io/CODaC}
}

\input{math_commands}

\begin{document}
\twocolumn[{%
\renewcommand\twocolumn[1][]{#1}%
\maketitle\vspace{-2em}
\includegraphics[width=.99\textwidth]{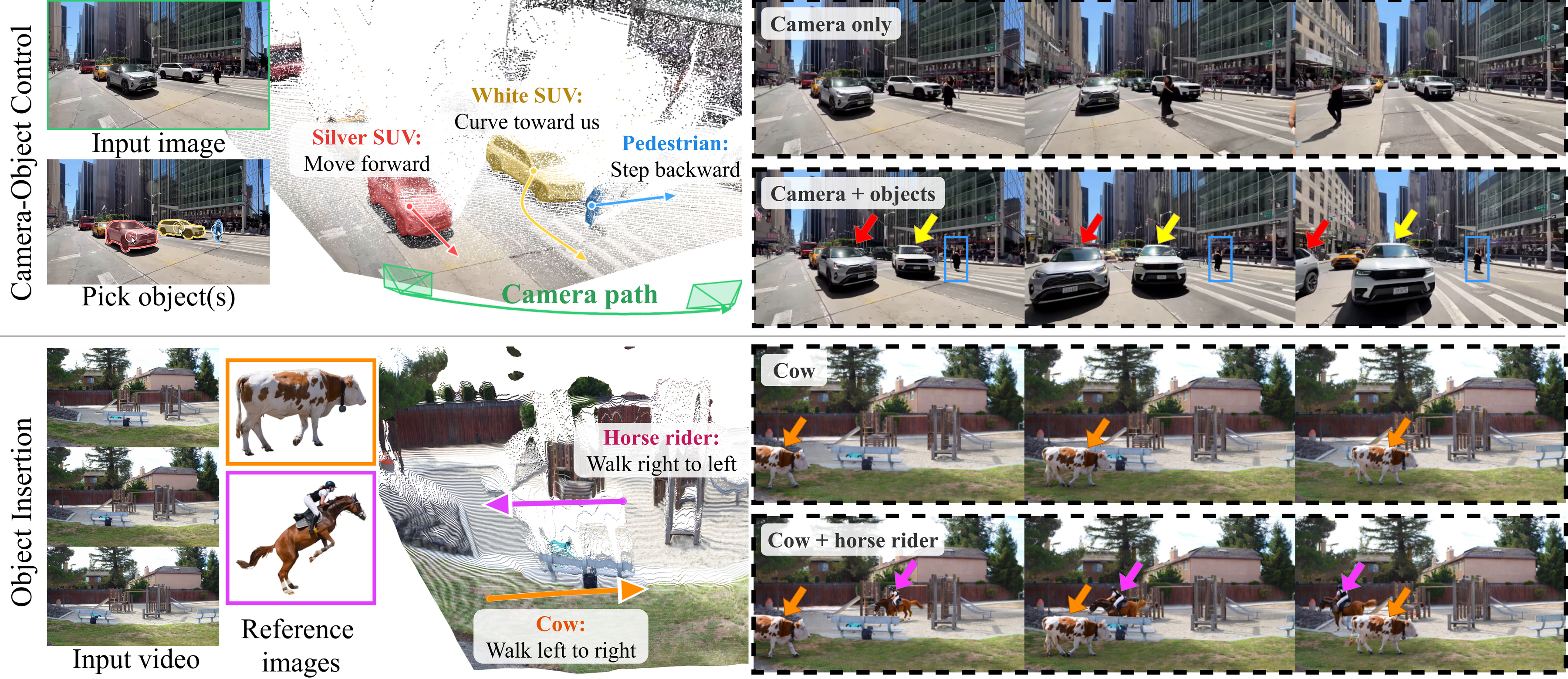}
\captionsetup{hypcap=false}
\captionof{figure}{
CODaC enables joint camera and object motion control and reference-guided video object insertion using sparse 3D trajectories.
On the \textbf{top panel}, given a single image and the same camera path, camera-only generation (first row) lets scene dynamics evolve naturally e.g. pedestrian crosses the road, while joint control (second row) moves both SUVs independently and makes the pedestrian step backward.
On the \textbf{bottom panel}, CODaC inserts a cow (first row) or both a cow and a horse rider following independent trajectories (second row) into an existing video, preserving their appearance and natural motion.
Textual motion descriptions are illustrative and are not provided to the model.
For better visibility, please zoom in or refer to our supplementary videos.
}
\label{fig:teaser}
\vspace{0.2em}
}]
\input{secs_arxiv/0_abstract}    
\input{secs_arxiv/1_intro}

\input{secs_arxiv/2_relatedwork}
\input{secs_arxiv/3_method}

\input{secs_arxiv/4_result_arxiv}

{
    \small
    \bibliographystyle{ieeenat_fullname}
    \bibliography{main}
}

\input{secs_arxiv/X_suppl_arxiv}
\clearpage
\input{secs_arxiv/X_suppl_figs}

\end{document}

%% file: preamble.tex
\usepackage{graphicx}
\usepackage{booktabs}
\usepackage{multirow}
\usepackage{xcolor,colortbl}

\makeatletter
\renewcommand{\paragraph}{%
  \@startsection{paragraph}{4}%
  {\z@}{0.2ex \@plus 0.3ex \@minus .2ex}{-1em}%
  {\normalfont\normalsize\bfseries}%
}
\makeatother

%% file: math_commands.tex
\usepackage{amsmath,amsfonts,bm}

\def\eqref#1{equation~\ref{#1}}

\def\1{\bm{1}}

\def\vc{{\bm{c}}}
\def\vd{{\bm{d}}}

\def\vh{{\bm{h}}}

\def\vo{{\bm{o}}}

\def\vu{{\bm{u}}}

\def\vx{{\bm{x}}}

\DeclareMathAlphabet{\mathsfit}{\encodingdefault}{\sfdefault}{m}{sl}
\SetMathAlphabet{\mathsfit}{bold}{\encodingdefault}{\sfdefault}{bx}{n}

\def\gC{{\mathcal{C}}}

\def\gT{{\mathcal{T}}}

%% file: secs_arxiv/0_abstract.tex
\begin{abstract}
We present \emph{CODaC}, a framework for video generation and editing with explicit \emph{3D} control over camera motion and the motion trajectories of objects.
From a single image, a camera trajectory, and sparse 3D strokes for multiple objects, our method generates videos following the specified camera and object motion.
Beyond controlling existing objects, we extend 3D stroke-based control to \emph{reference-guided video object insertion}, where an object specified by a single reference image is synthesized into a given video along a specified 3D trajectory while preserving the surrounding scene.
We also introduce \emph{CODaC-Video}, a dataset of 100K videos with dense annotations of camera poses and 3D object trajectories.
Experiments demonstrate that CODaC accurately follows user-specified camera and object trajectories, reducing 3D object trajectory error by 37\% compared to prior methods.
In a user study of reference-guided insertion, 94\% of ratings confirm trajectory adherence and reference fidelity, and participants prefer CODaC over baselines in 99\% of decisive comparisons.
\end{abstract}

%% file: secs_arxiv/1_intro.tex
\section{Introduction}
Video Generation Models trained on internet-scale data acquire abundant knowledge about the appearance, geometry, and object dynamics~\cite{ma2025controllable, huang2025vid2world, deepverse, mao2025yume, li2025vmem, menapace2021playable}.
However, this knowledge remains implicit, making precise 3D control of generated content challenging.
Ideally, users should be able to independently specify how a camera moves, how objects move within a scene, and which new objects should appear and move over time.
In this work, we address the problem of controlling video generation through user-specified 3D camera and object trajectories, enabling precise spatial control for both generating videos from a single image and editing existing videos.

A fundamental challenge in controllable video generation is designing control signals that are easy to specify yet expressive enough to constrain the generated content.
Existing approaches commonly rely on 2D motion cues such as point trajectories or optical flow~\cite{wang2024motionctrl, burgert2025go, chu2026wan}, which are intuitive to specify by drawing strokes directly on an image but can be ambiguous in 3D, particularly when the camera and objects move simultaneously.
Recent methods address this ambiguity using 3D-aware representations~\cite{zhang2026symphomotion, zheng2026versecrafter}, but require more detailed geometric and motion specifications and still struggle to faithfully reproduce user-specified object trajectories under simultaneous camera movement (Fig.~\ref{fig:2d_3d_ourcondn}, \ref{fig:motion_control_main}).
We instead consider controlling multiple objects using sparse 3D strokes, which users can intuitively draw within a coarse 3D scene inferred from a single image, and independently specify the camera path (Fig.~\ref{fig:teaser} top panel).

Beyond controlling existing objects, another challenging and unexplored capability is to insert new objects into an existing video at user-specified 3D trajectories while maintaining a coherent scene.
A recent method, PISCO~\cite{gao2026pisco} requires users to specify the object's location, scale, and orientation in selected frames in the video, which can be challenging for complex object motion and changing viewpoints. 
We extend sparse 3D trajectory control to this setting, allowing users to specify an object through a single reference image and draw its desired trajectory within a coarse 3D reconstruction of the scene (Fig.~\ref{fig:teaser} bottom panel).

\begin{figure}[!htbp]
    \centering
    \vspace{0.2em}
    \includegraphics[width=\linewidth]{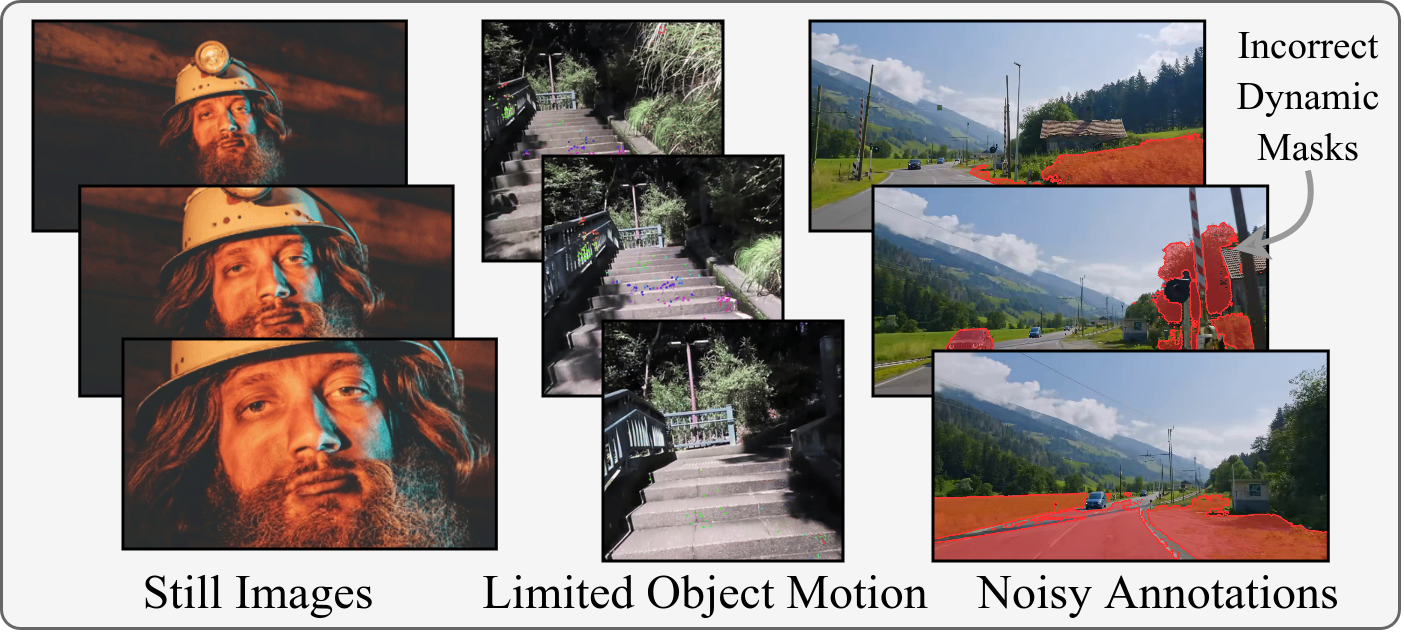}
    \caption{Limitations of existing video datasets~\cite{nan2025openvid, jin2025stereo4d, wang2025spatialvid}.} 
    \label{fig:dataset_issues}
    \vspace{0.2em}
\end{figure}

Learning these controls by finetuning video generators requires videos with accurate camera poses, scene depth, and 3D object trajectories, while insertion additionally requires paired videos with and without the target object.
Existing video datasets often contain clips with very little camera or object motion, and noisy or incomplete spatial annotations, making them unreliable for these tasks (Fig.~\ref{fig:dataset_issues}).

To address these limitations, we introduce \emph{CODaC-Video}, a large-scale dataset of real-world videos, carefully selected for sufficient camera motion, object dynamics and annotated with per-frame camera poses and 3D object trajectories (Sec. ~\ref{sec:data}).
Our dataset contains over 100K videos at 720p resolution with spatial annotations at approximately 15-20 frames per second, providing over $2\times$ more training clips compared to related datasets~\cite{zhang2026symphomotion, zheng2026versecrafter}.
We further derive 20K paired examples for object insertion by removing tracked objects from existing videos, providing supervision for reference-guided insertion along 3D trajectories.

We propose \emph{CODaC}, a spatial conditioning framework that directly maps sparse 3D camera and object trajectories into features aligned to the video generator's spatiotemporal representations.
Rather than rendering approximate object geometry, we project the desired object trajectories into the corresponding camera views and inject the resulting geometric cues into the generator at multiple layers (Sec.~\ref{sec:arch}).
This constrains where objects should move while leaving their detailed appearance and articulation to the generative model, enabling both joint camera and object control and reference-guided object insertion (Sec.~\ref{sec:cam_obj_control}, ~\ref{sec:obj_insert}).

Our method outperforms existing 2D and 3D based motion-control approaches, reducing 3D object trajectory error by 37\% and camera rotation error by 48\% compared to the best baselines for each metric, while also achieving the lowest FVD.
User studies further show that participants prefer CODaC over existing methods in 95\% of decisive comparisons for trajectory adherence, motion naturalness, and overall realism (Sec.~\ref{sec:motion_control_results}). %
For reference-guided object insertion, 94\% of user ratings confirm trajectory adherence and reference appearance fidelity, with participants preferring CODaC over PISCO in 99\% of decisive comparisons (Sec.~\ref{sec:insertion_results}).
These results demonstrate how explicit 3D control enables users to manipulate camera viewpoints, animate objects, and introduce new content into existing videos.

%% file: secs_arxiv/2_relatedwork.tex
\section{Related Work}

\begin{figure*}[t]
\centering
\includegraphics[width=0.99\linewidth]{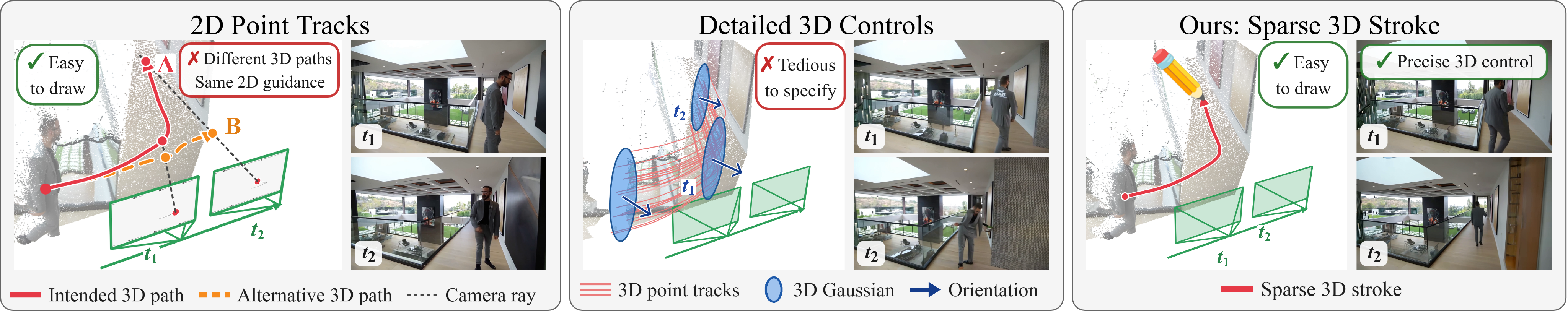}
\caption{
(Left) Different 3D trajectories (red and orange) produce similar 2D guidance, causing Wan-Move~\cite{chu2026wan} to turn the person toward the camera instead of walking away.
(Middle) Existing 3D-aware methods~\cite{zheng2026versecrafter,zhang2026symphomotion} use more elaborate controls, such as 3D point tracks or oriented Gaussians, yet still produce inaccurate motion.
(Right) CODaC follows a single sparse 3D stroke, leaving the object's turning, articulation, and appearance to the generator.
Frames at $t_1$ and $t_2$ show two representative moments of the generated motion.
}
\label{fig:2d_3d_ourcondn}
\end{figure*}

\paragraph{\textbf{Camera Control.} } Camera-controlled video models~\cite{he2024cameractrl, bahmani2025ac3d, bahmani2025vd3d, he2025cameractrl} inject camera information into video diffusion models for viewpoint control, using camera extrinsics and intrinsics as positional embeddings~\cite{he2024cameractrl, he2025cameractrl} or explicit 3D priors~\cite{ren2025gen3c}.
While these methods achieve promising results in viewpoint control, they do not provide simultaneous control over object trajectories.
In contrast, \emph{CODaC} enables \textbf{joint control over camera trajectories and multiple dynamic objects}, trained on carefully curated real-world videos containing diverse camera and object motion.

\paragraph{\textbf{Object Motion Control.} } 
Existing approaches to object motion control commonly rely on 2D cues such as bounding boxes~\cite{boxy, phung2026trace} or point trajectories~\cite{chu2026wan}.
While intuitive to specify, these cues lack explicit 3D grounding and become ambiguous under large viewpoint changes.
Recent methods have explored 3D-aware motion representations, including 3D point tracks~\cite{lee2025generative}, object-level trajectory embeddings~\cite{zhang2026symphomotion}, and rendered 4D geometric control maps~\cite{zheng2026versecrafter}.
Although these representations offer detailed control, specifying the motion of multiple points or manipulating an object's 3D extent and orientation can be challenging, especially when it turns or changes pose (see Fig. \ref{fig:2d_3d_ourcondn}).
In contrast, \emph{CODaC} controls each object's trajectory using a \textbf{single sparse 3D stroke} drawn within a coarse reconstruction of the input scene.
This enables accurate trajectory control under camera motion while leaving the object's orientation and articulation to the generative model.

\paragraph{\textbf{Video Object Insertion.}}
Video inpainting~\cite{chen2021deep, zheng2025lanpaint, bian2025videopainter} and reference-guided video editing methods~\cite{ma2025controllable, vace} enable users to modify existing videos or introduce new objects into a scene.
However, conventional approaches often require spatial masks or image-space guidance to specify where the inserted object should appear.
More recently, PISCO~\cite{gao2026pisco} enables reference-based object insertion using sparse keyframe conditions, but requires users to provide object cutouts with their desired placement and appearance already specified in selected frames.
Such specifications can be difficult to provide from a single reference image, as users must anticipate how the object's size and appearance change with its 3D motion and camera viewpoint.
In contrast, \emph{CODaC} enables reference-guided object insertion using a \textbf{single reference image and a sparse 3D trajectory}.
Unlike keyframe-based approaches, our method does not require explicit object placements or scales at selected frames, leaving the object's changing size, orientation, and appearance to the generative model.

%% file: secs_arxiv/3_method.tex
\section{Method}

We first describe the construction of \emph{CODaC-Video} (Sec.~\ref{sec:data}), followed by our spatial conditioning architecture (Sec.~\ref{sec:arch}) and its application to joint camera--object control and reference-guided insertion (Sec.~\ref{sec:cam_obj_control}, \ref{sec:obj_insert}).

\subsection{CODaC-Video}
\label{sec:data}

\begin{figure*}[t]
\centering
\includegraphics[width=0.99\linewidth]{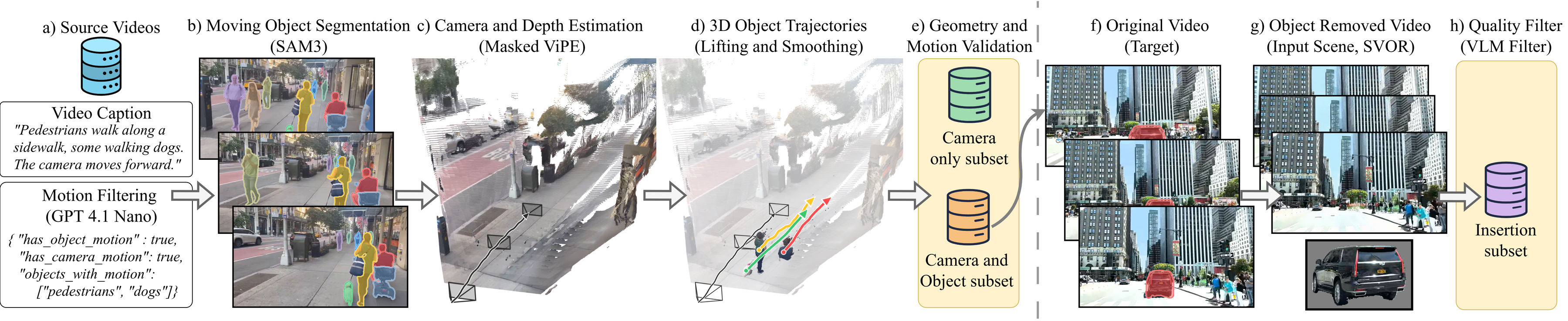}
\caption{
(a--e) We filter real-world videos for meaningful motion and recover camera poses, scene depth, and 3D object trajectories using SAM3 and ViPE, followed by geometric and motion validation.
The resulting videos are divided into camera and camera--object control subsets.
(f--h) We construct paired training data for reference-guided object insertion by removing selected objects using SVOR and filtering failed removals using a VLM.
The original videos serve as training targets, while the object-removed videos are the input scenes.
}
\label{fig:data_pipe}
\end{figure*}

To train video generative models with explicit spatial control, we require videos annotated with camera poses, scene depth, and 3D object trajectories.
Recovering these annotations from monocular videos is challenging, as moving objects can interfere with camera pose and geometry estimation.
Moreover, existing datasets contain many videos with little camera or object motion, providing limited supervision for spatial control~\cite{jin2025stereo4d, wang2025spatialvid, nan2025openvid}.
We therefore construct \emph{CODaC-Video} by selecting real-world videos with meaningful motion and recovering their spatial annotations.

\paragraph{\textbf{Caption-based Video Filtering.}}
We begin with approximately 360K real-world videos curated from existing datasets~\cite{wang2025spatialvid, jin2025stereo4d}.
We use GPT-4.1-nano to identify camera motion and moving objects from structured video captions~\cite{wang2025spatialvid}.
We focus on objects such as people, animals, and vehicles that actively move through the scene, excluding passive motion such as flowing water or swaying trees.
The LLM also identifies the moving objects by name, which we later use as text prompts for object segmentation.
This retains about 155K videos for spatial annotation (Fig.~\ref{fig:data_pipe}(a)).

\paragraph{\textbf{Spatial Annotations.}}
For each selected video, we use the moving-object names identified during caption-based filtering as text prompts for SAM3~\cite{sam3}, which segments the corresponding objects and tracks their masks across frames (Fig.~\ref{fig:data_pipe}(b)).
We then recover camera poses and scene depth using ViPE~\cite{huang2025vipe}, masking out the segmented objects to prevent their motion from affecting camera estimation (Fig.~\ref{fig:data_pipe}(c)).
To recover 3D object trajectories, we lift the segmented pixels into 3D using the estimated depth and camera poses.
For each object, we compute the geometric median of its reconstructed points at each frame, obtaining a 3D trajectory that we smooth to reduce depth errors (Fig.~\ref{fig:data_pipe}(d)).

\paragraph{\textbf{Geometry and Motion Validation.}}
We check geometric consistency using feature correspondences in static regions, rejecting videos with inconsistent reprojections or depth estimates.
We further retain object trajectories that exhibit meaningful motion independent of camera movement.
While all segmented moving objects are masked during camera estimation, only those with reliable trajectories are used for explicit motion supervision, leaving the remaining scene dynamics to the generative model.

\paragraph{\textbf{Camera and Object Control Data. }}
Videos with reliable camera estimates but no valid moving-object trajectories are retained for camera-control training, while those with valid object trajectories are used for joint camera and object control (Fig.~\ref{fig:data_pipe}(e)).
The resulting \emph{CODaC-Video} dataset contains approximately 100K annotated videos across camera-only and joint camera--object control subsets, with annotations at 15--20 fps.
This provides over $2\times$ more training clips compared to recent camera and object control datasets~\cite{zhang2026symphomotion, zheng2026versecrafter}.
Constructing the annotations required 8,000 GPU-hours, and we will release the dataset publicly.

\paragraph{\textbf{Paired Insertion Training Data.}}
While \emph{CODaC-Video} provides camera and object trajectories, reference-guided insertion additionally requires paired videos with and without the target object.
Since such real-world pairs are not readily available, we construct them by removing selected objects using SVOR~\cite{hu2026ideal}.
We first filter candidate objects based on their segmentation masks and recovered geometry, excluding cases with severe occlusion or large image coverage where reliable object removal is challenging.
For each selected object, we sample a temporal window from the original video as the reconstruction target and remove the object from this window to obtain the input scene (Fig.~\ref{fig:data_pipe}(f--g)).
Since video object removal can introduce artifacts or leave remnants of the original object, we use a VLM quality filter~\cite{team2023gemini} to reject unsuccessful removals (Fig.~\ref{fig:data_pipe}(h)).

To construct the reference image, we extract the same object from another frame of the original video, preferably outside the target training window.
We tightly crop the object and scale it to fill a neutral background (bottom right Fig. \ref{fig:data_pipe}).
Sampling the reference outside the target window reduces direct visual correspondence, encouraging the model to learn the object's appearance rather than copy the target frames.
This process yields approximately 20K paired insertion training examples.

\subsection{CODaC Architecture}
\label{sec:arch}

\begin{figure*}[t]
\centering
\includegraphics[width=0.99\linewidth]{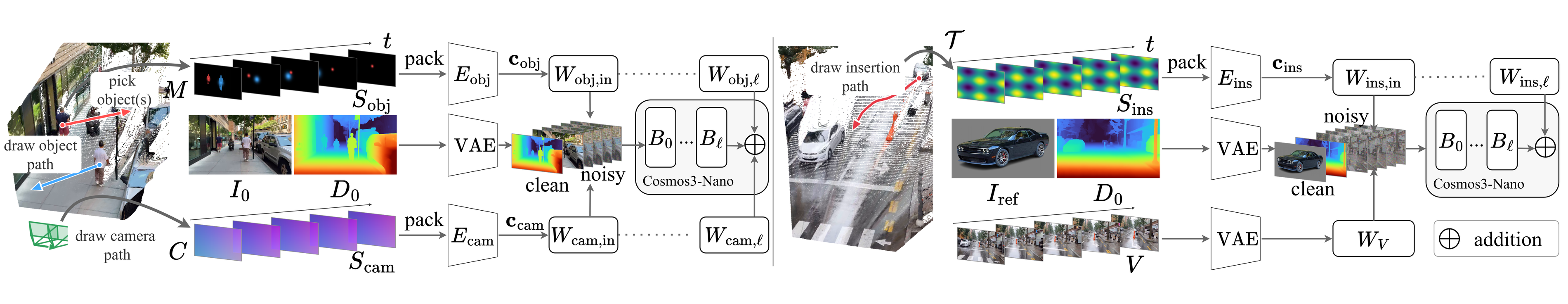}
\caption{(Left) For camera--object motion control, we construct spatial prompts $S_{\mathrm{cam}}$ and $S_{\mathrm{obj}}$ from the specified camera path and 3D object trajectories.
The input image and estimated depth provide additional visual and geometric context.
(Right) For reference-guided object insertion, we construct a spatial prompt $S_{\mathrm{ins}}$ from the desired 3D trajectory and condition the generator on the input scene video, reference image, and scene depth.
In both cases, the spatial prompts are encoded and injected into the video generator to guide motion.}
\label{fig:method}
\end{figure*}

\paragraph{\textbf{Backbone.}}

We build \emph{CODaC} on top of Cosmos3-Nano~\cite{nvidia2026cosmos3}, a pretrained video generative model.
At each denoising step, the model processes noisy video tokens together with clean visual tokens that provide context from the input.
To enable explicit 3D control, we design a spatial conditioning framework that translates user specified 3D trajectories (for cameras or for existing and new objects) into spatially aligned features for the video generator.
As illustrated in Fig.~\ref{fig:method}, we adapt this framework to joint camera and object motion control (left) and reference-guided object insertion (right), using task-specific spatial prompts and visual inputs.
We train separate models for the two tasks. %

\paragraph{\textbf{Spatial Prompts.}}
We represent the desired spatial controls using \emph{spatial prompts}, which describe how the scene should evolve geometrically over time.
Depending on the task, these prompts specify camera trajectories, the motion of existing objects, or the desired locations of newly inserted objects.
We denote the spatial prompt for a task $\tau$ as $S_\tau$, constructed from the annotations in \emph{CODaC-Video} during training and from user-specified controls at inference.

\paragraph{\textbf{Condition Encoding and Injection.}}
Each spatial prompt $S_\tau$ is constructed on a spatiotemporal grid aligned with the video frames.
We group its features into patches matching the video tokenizer's temporal and spatial stride, then concatenate the values within each patch to form a feature vector aligned with each video token.
We use separate MLPs $E_\tau$ to encode the camera, object motion, and insertion prompts into conditioning features.
These features are projected into the transformer's feature space using zero init linear layers $W_{\tau,\ell}$ and added to the generated video tokens, at the input and selected transformer layers (Fig.~\ref{fig:method}).

Formally, let $\vh_\ell$ and $\vh_{\ell+1}$ denote the transformer token features before and after the $\ell$-th layer, respectively, and $B_\ell$ the corresponding transformer block.
We incorporate spatial conditioning as
\begin{equation}
    \label{eq:inject}
    \begin{aligned}
        \vc_\tau &= E_\tau(S_\tau), \\
        \vh_{\ell+1} &= B_\ell(\vh_\ell)
        + \sum_\tau W_{\tau,\ell}(\vc_\tau),
    \end{aligned}
\end{equation}
where $\vc_\tau$ denotes the encoded spatial prompt and $\tau$ indexes the active control signals.
By aligning spatial conditioning with the video tokens and injecting it at multiple transformer layers, we provide localized guidance as the video representations evolve throughout the network.
This simple residual formulation avoids additional attention modules, instead allowing the existing transformer layers to learn how to incorporate the spatial controls.
The task-specific encoders $E_\tau$ and zero-initialized projections $W_{\tau,\ell}$ are optimized jointly with the generative backbone.
These residuals are applied only to generated video tokens, without modifying the clean visual conditioning tokens.

\subsection{Controlling Cameras and Object Dynamics}
\label{sec:cam_obj_control}

We first consider generating videos from a single image $I_0$, with explicit control over camera motion and the 3D trajectories of multiple objects.
We estimate a first frame depth map $D_0$ from $I_0$ to construct a coarse 3D scene in which users can draw camera paths and object trajectories (Fig.~\ref{fig:method} left, see suppl. video for the interface).
We denote the camera trajectory, consisting of camera poses and intrinsics, by $\gC$.
For each selected object, we denote its first-frame mask by $M$ and its trajectory by $\gT=\{\vx_t\}_{t=0}^{T-1}$, where $\vx_t \in \mathbb{R}^3$ specifies the desired 3D position of the object's center at frame $t$.
All camera poses and object trajectories are expressed relative to the first camera.

\paragraph{\textbf{Camera Spatial Prompt.}}
Following prior work~\cite{he2024cameractrl, he2025cameractrl}, we encode the camera trajectory $\gC$ as Plucker ray embeddings.
For each frame, we use its camera pose and intrinsics to construct a field of rays expressed in the first camera's coordinate frame.
The camera spatial prompt is defined as
\begin{equation}
    \label{eq:camera_prompt}
    S_{\mathrm{cam}} =
    \left\{\left[\vd_t,\,\vo_t\times\vd_t\right]\right\}_{t=0}^{T-1}.
\end{equation}
where $\vd_t$ denotes the field of unit ray directions and $\vo_t$ is the camera center, with the cross product evaluated at each grid location.
We pack the resulting ray maps to align with the video tokens, then encode them using $E_{\mathrm{cam}}$ and inject the conditioning through Eq.~\ref{eq:inject}.

While Plucker rays describe the desired camera views, the resulting visual motion also depends on the underlying scene geometry, as near and distant surfaces exhibit different parallax under the same camera motion.
We additionally condition the generator on the same first-frame depth map $D_0$ used to construct the coarse 3D scene for specifying controls.
We encode $D_0$ as a log-depth image using the pretrained video VAE and append the encoded tokens to the transformer input as a separate clean visual condition.
These depth tokens remain unnoised during diffusion and interact with the video tokens through self-attention.
Since the user-specified trajectories are drawn in the 3D scene constructed from $D_0$, this provides a consistent geometric context for the generator to interpret their projected motion.

\paragraph{\textbf{Object Motion Spatial Prompt.}}
While object trajectories are specified in 3D, video generators operate on features aligned with the image plane.
We therefore project each object's desired 3D position $\vx_t$ into the corresponding camera view and construct a 2D Gaussian weight map $G_t$ centered at the projected location.
This provides spatial guidance for where the object should appear in each frame, accounting for both object and camera motion.
The Gaussian's width is initialized from the area of the first-frame object mask $M$ and adjusted according to depth to approximate changes in the object's apparent size.

To associate each object with its trajectory, we assign it a random 16-dimensional identity vector $\bm{\phi}$, shared across the sequence.
These vectors are orthogonal across objects and resampled for each training clip, so they do not represent fixed object identities.
Object spatial prompt is given by
\begin{equation}
    \label{eq:obj_prompt}
    S_{\mathrm{obj}} =
    \left(
        M\bm{\phi},\,
        \left\{
            \left[G_t\bm{\phi},\,G_t\vx_t,\,G_t\right]
        \right\}_{t=0}^{T-1}
    \right).
\end{equation}
Here, the same identity vector appears in the initial mask $M\bm{\phi}$ and the per-frame trajectory features $G_t\bm{\phi}$, associating each object to its desired path.
The term $G_t\vx_t$ represents the object's 3D position scaled by the Gaussian weight at each spatial location, while the final $G_t$ channel retains these weights.
For multiple objects, we sum their features.

We pack the mask and Gaussian features to match the video tokens, with mask information included only at the first frame.
The resulting prompt is encoded using $E_{\mathrm{obj}}$ and injected alongside camera conditioning through Eq.~\ref{eq:inject}, as illustrated in Fig.~\ref{fig:method} (left).
This allows the model to control multiple object trajectories without requiring explicit object geometry or per-frame segmentation masks.

\paragraph{\textbf{Training and Inference.}}
We train \emph{CODaC} in two stages, first finetuning the generator for camera control using videos with camera annotations, and then initializing the joint camera object model from this checkpoint to learn object motion control.
During training, we use the first frame depth $D_0$ from the reconstructed annotations in \emph{CODaC-Video}, while at inference we estimate it from $I_0$ using a monocular depth estimator~\cite{wang2026moge}.
The estimated depth is also used to construct the coarse 3D scene for specifying user controls, ensuring a consistent geometric reference between the trajectories and the generator's depth input.
We randomly drop camera conditioning during the first stage, and either object conditioning or both camera and object conditioning during the second stage, enabling classifier-free guidance (CFG) to adjust their influence independently at inference.
The user's camera trajectories and object strokes are converted into spatial prompts to generate videos with the desired camera and object motion (Fig.~\ref{fig:method} left).

\subsection{Reference-Guided Video Object Insertion}
\label{sec:obj_insert}

We next consider inserting a reference object into an existing video along a user-specified 3D trajectory.
Given a scene video $V$, a reference object image $I_{\mathrm{ref}}$, and a trajectory $\gT$, our goal is to synthesize a video in which the inserted object follows the specified motion while preserving the appearance and dynamics of the original scene.
As in Sec.~\ref{sec:cam_obj_control}, we estimate a first-frame depth map $D_0$, here from the scene video $V$, to construct a coarse 3D scene for specifying the trajectory and to provide geometric context to the generator.
The reference image specifies the object's appearance, while the generator infers its changing size and orientation without requiring per frame object masks or keyframe placements.

\paragraph{\textbf{Object Insertion Spatial Prompt.}}
Unlike existing-object control (Sec.~\ref{sec:cam_obj_control}), an inserted object has no initial mask to establish its spatial extent in the target scene.
The reference image provides its appearance but does not specify its size or orientation within the scene.
We therefore represent the insertion trajectory using positional features without prescribing the object's spatial extent, allowing the generator to infer its apparent size and orientation from the reference appearance and scene context.

Given the desired trajectory $\gT$, we project each 3D position $\vx_t$ into the corresponding camera view using the recovered camera poses of $V$, obtaining its image location $\vu_t$ and depth $z_t$.
We construct a 2D offset map $\Delta_t$ on the image-aligned feature grid by computing the normalized displacement from each grid location to the projected object center $\vu_t$.
The insertion spatial prompt is defined as
\begin{equation}
\label{eq:insertion_prompt}
S_{\mathrm{ins}} =
\{
\left[\gamma(\Delta_t),\log z_t,\vx_t\right]
\}_{t=0}^{T-1}.
\end{equation}
where $\gamma$ encodes the normalized offsets using sinusoidal features~\cite{mildenhall2021nerf}.
The depth $z_t$ is measured in the target camera view, while $\vx_t$ is expressed in the first camera's coordinate frame.
Both are shared across spatial locations within each frame.
The resulting prompt is packed, encoded using $E_{\mathrm{ins}}$, and injected into the generator through Eq.~\ref{eq:inject} (Fig. \ref{fig:method} right).

\paragraph{\textbf{Scene and Reference Conditioning.}}
In addition to the insertion spatial prompt, we condition the generator on the input scene video $V$, reference image $I_{\mathrm{ref}}$, and first-frame scene depth $D_0$, as illustrated in Fig.~\ref{fig:method} (right).
To preserve the scene's appearance and dynamics, we encode $V$ using the pretrained video VAE and add its features, after a learnable projection, to the corresponding noisy video tokens at the transformer input.
We encode $I_{\mathrm{ref}}$ and $D_0$ as separate clean visual tokens and concatenate them with the noisy video tokens along the sequence dimension, allowing the generator to attend to the reference appearance and scene geometry.
Unlike the image-to-video setting (Sec.~\ref{sec:cam_obj_control}), all output frames, including the first, are generated.

\paragraph{\textbf{Training and Inference.}}
We train the insertion model to reconstruct the original video from its object removed counterpart $V$, reference image $I_{\mathrm{ref}}$, and 3D trajectory $\gT$, jointly fine-tuning the generative backbone and conditioning modules.
Since most of each target video is already present in the input scene, we apply a higher loss weight to regions containing the inserted object to encourage accurate object synthesis.
During training, the first-frame depth from \emph{CODaC-Video} still contains the removed object's geometry.
To prevent this information from leaking into the conditioning, we estimate depth from the first frame of the object removed video~\cite{lin2025depth} and use it to replace the removed region, aligning its scale with the surrounding depth.
We additionally apply similar replacements to randomly selected regions to discourage the model from using these modifications to infer the insertion location.
To enable classifier-free guidance (CFG), we randomly omit the reference image and trajectory, using the object-removed video as the reconstruction target in these samples.
At inference, we estimate camera poses and first-frame depth $D_0$ from the input scene video $V$ to construct a coarse 3D scene in which users can specify the insertion trajectory (see suppl. video).

We further evaluate the key design choices from Sec.~\ref{sec:cam_obj_control}, ~\ref{sec:obj_insert} through ablations in the suppl. material.

%% file: secs_arxiv/4_result_arxiv.tex
\section{Experiments}

\begin{figure*}[t]
\centering
\includegraphics[width=0.99\linewidth]{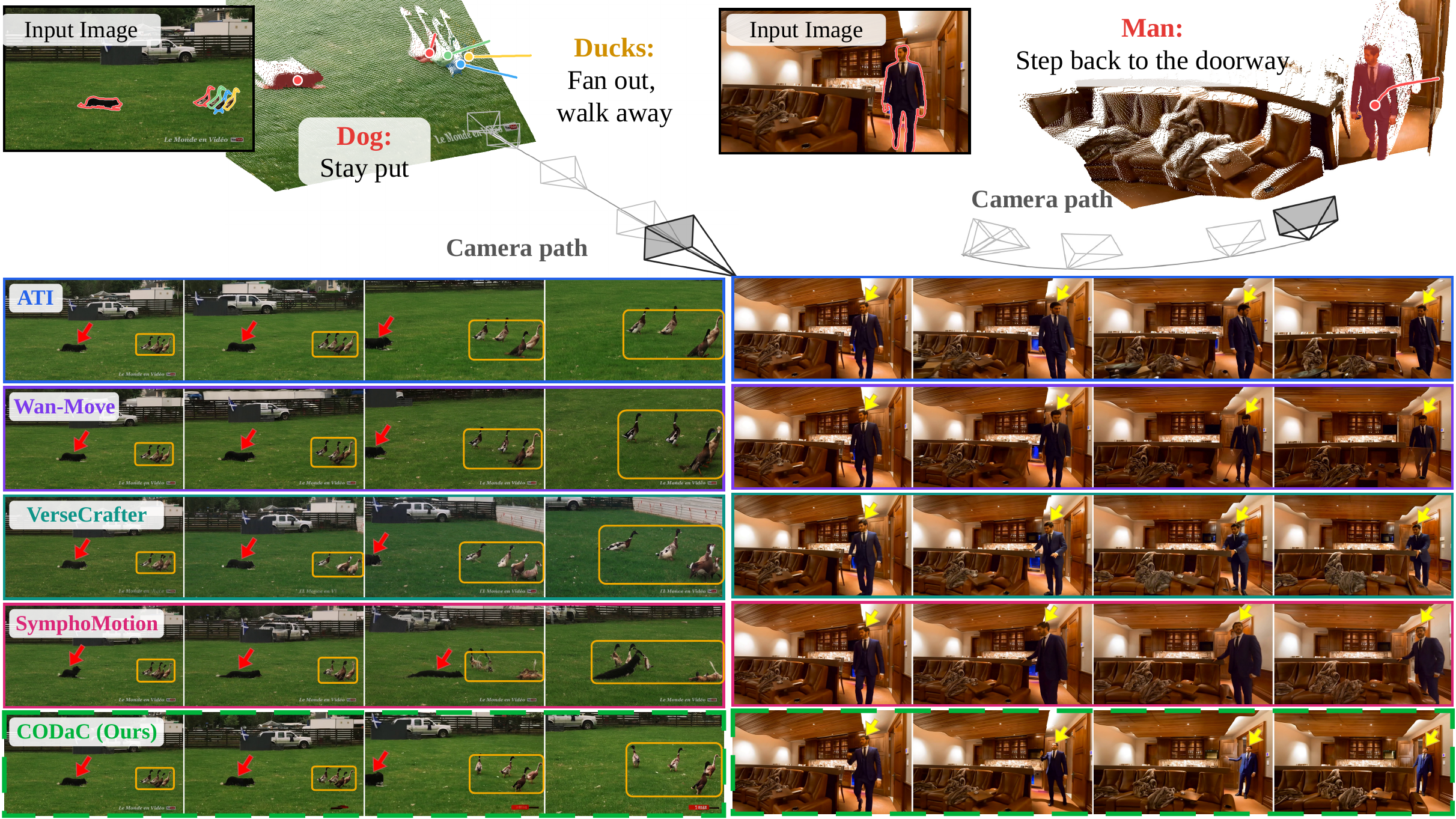}
\caption{
Qualitative comparison of camera and object motion control.
(Top) Input images and 3D controls for ducks moving away while a dog remains stationary (left), and a man stepping backward toward a doorway (right).
(Bottom) Representative generated frames from each method, with colored boxes and arrows highlighting the controlled objects.
}
\label{fig:motion_control_main}
\end{figure*}

\begin{figure*}[t]
\centering
\includegraphics[width=0.99\linewidth]{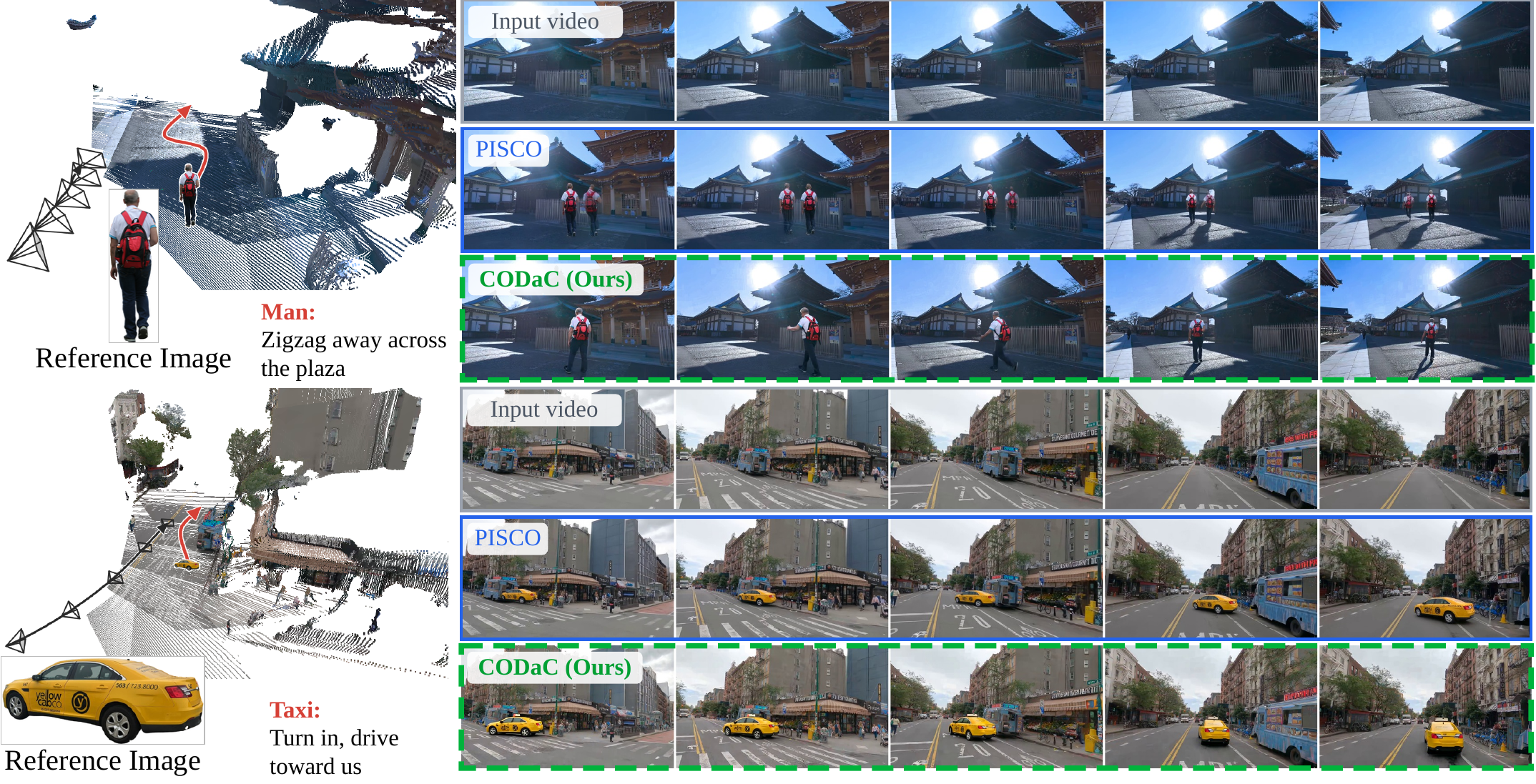}
\caption{
Qualitative comparison of reference-guided object insertion.
(Left) Reference images and specified 3D insertion trajectories for a man (top) and a taxi (bottom).
(Right) Representative frames from the input videos and generated results, arranged in labeled rows.
}
\label{fig:insertion_main}
\end{figure*}

We evaluate \emph{CODaC} on camera and object motion control and reference-guided insertion through quantitative benchmarks, qualitative comparisons, and perceptual user studies.

\subsection{Implementation Details}
\label{sec:impl}

We build our models on Cosmos3-Nano~\cite{nvidia2026cosmos3}, which consists of separate video understanding and generation branches.
We finetune the video generation transformer jointly with our spatial conditioning modules, while keeping the understanding branch frozen.
We use AdamW with a learning rate of $5e^{-5}$ for pretrained components and $1e^{-4}$ for the new conditioning modules, with 100 warmup iterations.
We train on 97-frame video clips ($\approx$ 5--6.5 seconds at 15--20 fps) at $832\times480$ resolution using up to 8 H100 GPUs, with a global batch size of 48.
For motion control, we first train the camera model for 20K iterations and then initialize the joint camera object model from this checkpoint, training for another 20K iterations.
For reference-guided insertion, we train a separate model for 5K iterations.
At inference, we use UniPC sampling~\cite{zhao2023unipc} with 35 denoising steps and guidance scales of 3 for camera and object motion control and 1.5 for object insertion.
Generating a 97-frame video takes approximately 35 seconds on a single H100 GPU for both tasks with CFG.

\subsection{Camera and Object Motion Control}
\label{sec:motion_control_results}

\paragraph{\textbf{Benchmark.}}
We evaluate \emph{CODaC} on 316 held-out videos spanning camera and object motion control.
The benchmark covers diverse scenes, camera movements, and object trajectories, including challenging examples with large viewpoint changes.
For each video, we use its first frame and annotated trajectories as input, with the original video as ground truth.
We evaluate the final joint camera--object control model throughout, disabling object conditioning for camera-only examples.

\paragraph{\textbf{2D Motion Control Baselines.}}
We compare against ATI~\cite{wang2025ati} and Wan-Move~\cite{chu2026wan}, which use 2D point trajectories.
We derive their conditioning from the specified 3D trajectories by reprojecting background points sampled from the first-frame depth map under the desired camera motion, and moving points within each object's initial mask according to its 3D trajectory.

\paragraph{\textbf{3D Motion Control Baselines.}}
We compare against SymphoMotion~\cite{zhang2026symphomotion} and VerseCrafter~\cite{zheng2026versecrafter}, constructing their 3D conditioning from our annotated camera and object trajectories.
Since SymphoMotion supports at most two controlled objects, we restrict its conditioning accordingly.

\paragraph{\textbf{Evaluation Metrics.}}
We evaluate camera and object trajectory accuracy using two reconstruction pipelines to avoid any potential bias from our training annotations: (1) SAM3+ViPE~\cite{sam3,huang2025vipe} (Sec.~\ref{sec:data}) and (2) an independent pipeline using VGGT-Omega~\cite{wang2026vggt} for cameras and depth, and CoTracker3~\cite{Karaev_2025_ICCV} for object motion.
Each pipeline reconstructs both generated and real videos to compare the recovered trajectories.
For camera control, we measure rotation error (RotErr) as the angular difference between camera orientations and translation error (TransErr) as camera center displacement normalized by median scene depth.
Object trajectory error (ObjErr) measures differences in 3D object displacement relative to the first frame, normalized by the object's initial distance from the camera.
These normalizations account for differences in scene scale and object distance, with TransErr and ObjErr reported as percentages.
We fix the metric scale using first frame depth without aligning generated trajectories to their targets.
Since reconstruction can fail for some trajectories, we average errors over frames and report medians over the subset successfully reconstructed by all methods within each pipeline.
We additionally report FVD~\cite{Unterthiner2018} for video quality.

\begin{table}[t]
\centering
\caption{Quantitative results for camera--object motion control.}
\resizebox{\linewidth}{!}{%
\begin{tabular}{lccccccc}
\toprule
\multirow{2}{*}{Models} & \multicolumn{3}{c}{SAM3 + ViPE} & \multicolumn{3}{c}{VGGT-Omega + CoTracker3} & \multirow{2}{*}{FVD$\downarrow$} \\
\cmidrule(lr){2-4}\cmidrule(lr){5-7}
& RotErr ($^\circ$)$\downarrow$ & TransErr (\%)$\downarrow$ & ObjErr (\%)$\downarrow$ & RotErr ($^\circ$)$\downarrow$ & TransErr (\%)$\downarrow$ & ObjErr (\%)$\downarrow$ & \\
\midrule
ATI & 0.84 & 2.65 & 7.8 & 0.84 & 2.54 & 7.6 & 134 \\
Wan-Move & 1.10 & 3.01 & 9.1 & 0.98 & 2.76 & 8.8 & 127 \\
VerseCrafter & 0.62 & 1.86 & 10.9 & \cellcolor{black!15}0.52 & 1.81 & 10.1 & 172 \\
SymphoMotion & 0.60 & 4.08 & 14.3 & 0.61 & 3.93 & 12.2 & 167 \\
\midrule
Ours (Wan) & \cellcolor{black!15}0.60 & \cellcolor{black!15}1.81 & \cellcolor{black!15}7.6 & 0.53 & \cellcolor{black!15}1.81 & \cellcolor{black!15}6.8 & \cellcolor{black!15}99 \\
\textbf{Ours (Cosmos3)} & \cellcolor{black!30}\textbf{0.31} & \cellcolor{black!30}\textbf{1.59} & \cellcolor{black!30}\textbf{4.9} & \cellcolor{black!30}\textbf{0.34} & \cellcolor{black!30}\textbf{1.55} & \cellcolor{black!30}\textbf{5.0} & \cellcolor{black!30}\textbf{87} \\
\bottomrule
\end{tabular}}
\label{tab:motion_control1}
\end{table}

\paragraph{\textbf{Quantitative Results.}}
Table~\ref{tab:motion_control1} presents our quantitative results, where CODaC achieves the lowest errors across all metrics under both reconstruction pipelines, while also obtaining the best video quality.
To further evaluate our conditioning approach on a common pretrained video generator, we additionally train a variant of CODaC using Wan2.1-I2V-14B, the same backbone used by ATI and Wan-Move.
Due to its higher training cost, we use LoRA fine-tuning and half as many training iterations as our Cosmos3 variant (see suppl. material).
Despite this more constrained training setup, our Wan-based variant achieves strong camera and object trajectory accuracy and improves video quality over the competing Wan-based methods.

\begin{table}[t]
\centering
\caption{Pairwise camera--object motion control user study.}
\resizebox{\linewidth}{!}{%
\begin{tabular}{lccccc}
\toprule
& \multicolumn{5}{c}{CODaC Preferred over Existing Methods (\%)$\uparrow$} \\
\cmidrule(lr){2-6}
& ATI & Wan-Move & \shortstack{VerseCrafter} & \shortstack{SymphoMotion} & \textbf{Overall} \\
\midrule
Path    & 97 & 88 & 93 & 100 & \cellcolor{black!15}\textbf{95} \\
Motion  & 96 & 98 & 82 & 98  & \cellcolor{black!15}\textbf{95} \\
Realism & 93 & 97 & 82 & 95  & \cellcolor{black!15}\textbf{94} \\
\bottomrule
\end{tabular}}
\label{tab:motion_control2}
\end{table}

\paragraph{\textbf{User Study.}}
Since reconstruction metrics do not capture motion naturalness or realism, we conduct a user study on 27 held-out scenes.
Trajectories are specified through a 3D interface without inspecting generated results, allowing motion that differs from ground truth (see suppl.).
Participants compare \emph{CODaC} against each baseline on trajectory adherence, motion naturalness, and realism, with ties allowed.
Tab.~\ref{tab:motion_control2} reports non-tied preferences, with \emph{CODaC} favored in over 90\% of comparisons.

\paragraph{\textbf{Qualitative Results.}}
Fig.~\ref{fig:motion_control_main} shows two scenes involving challenging motion in depth under moving cameras. While 2D methods struggle with depth ambiguity and 3D methods exhibit incorrect motion or deformations, \emph{CODaC} accurately follows the input trajectories and preserves object appearance.

\subsection{Reference-Guided Video Object Insertion}
\label{sec:insertion_results}

\paragraph{\textbf{Baseline.}}

We compare against PISCO~\cite{gao2026pisco}, which uses sparse keyframe composites for object insertion.
We project each 3D trajectory into five keyframes, placing the reference object with scale determined by its aspect ratio and a manually specified physical height.
Unlike \emph{CODaC}, PISCO requires explicit object placement and scale at each keyframe.

\begin{table}[t]
\centering
\caption{User study evaluating reference-guided object insertion. }
\resizebox{\linewidth}{!}{%
\begin{tabular}{lcccc}
\toprule
& \multicolumn{3}{c}{Single-Video Rating: Yes + Partly (Partly)$\uparrow$ \%}
& \multicolumn{1}{c}{vs. PISCO$\uparrow$ (\%)} \\
\cmidrule(lr){2-4}\cmidrule(lr){5-5}
& Path & Ref. Match & Realism & Path Preference \\
\midrule
CODaC & 99 (5) & 100 (6) & 95 (41) & \cellcolor{black!15}\textbf{99} \\
\bottomrule
\end{tabular}}
\label{tab:insertion_user_study}
\end{table}

\paragraph{\textbf{User Study.}}
Since arbitrary insertions lack ground truth, we conduct two evaluations.
Participants first rate CODaC's trajectory adherence, reference fidelity, and realism as ``Yes'', ``Partly'', or ``No'', then compare trajectory adherence against PISCO, with ties allowed.
As shown in Tab.~\ref{tab:insertion_user_study}, 99\% and 100\% rate trajectory adherence and reference fidelity positively (``Yes'' or ``Partly''), respectively.
Among non-tied comparisons, 99\% prefer CODaC over PISCO.

\paragraph{\textbf{Qualitative Results.}}
Fig.~\ref{fig:insertion_main} compares reference-guided insertion against PISCO. CODaC follows both the zigzag and turning trajectories, while PISCO duplicates the inserted person or fails to reproduce the taxi's turn.

\begin{table}[t]
\centering
\caption{Ablation of several design choices. See suppl. for details.}
\label{tab:ablation}
\footnotesize
\setlength{\tabcolsep}{3pt}
\renewcommand{\arraystretch}{1.05}
\resizebox{\linewidth}{!}{%
\begin{tabular}{@{}lrr@{\hspace{10pt}}lrr@{\hspace{10pt}}lrr@{}}
\toprule
\multicolumn{3}{c}{Camera Control} &
\multicolumn{3}{c}{Object Control} &
\multicolumn{3}{c}{Object Insertion} \\
\cmidrule(lr){1-3}
\cmidrule(lr){4-6}
\cmidrule(lr){7-9}
Condition & RotErr ($^\circ$)$\downarrow$ & FVD$\downarrow$ &
Condition & ObjErr (\%)$\downarrow$ & FVD$\downarrow$ &
Condition & Center (px)$\downarrow$ & IoU$\uparrow$ \\
\midrule
Pose tokens & 3.11 & 292 &
Fixed $G_0\vx_t$ & 15.2 & 389 &
$\vx_t$ only & 10.5 & 0.55 \\

Plucker $S_{\mathrm{cam}}$ & 1.71 & 286 &
Projected $G_t$ & 7.4 & 375 &
$\gamma(\Delta_t),\log z_t$ & 6.8 & 0.62 \\

$+\,D_0$ & 2.30 & 283 &
$+\,\vx_t$ & 6.6 & 358 &
$+\,\vx_t$ & 5.7 & 0.62 \\

$+$ CFG &
\cellcolor{black!10}\textbf{1.56} &
\cellcolor{black!10}\textbf{270} &
$+$ CFG &
\cellcolor{black!10}\textbf{5.4} &
\cellcolor{black!10}\textbf{357} &
$+\,D_0$ &
\cellcolor{black!10}\textbf{4.8} &
\cellcolor{black!10}\textbf{0.64} \\
\bottomrule
\end{tabular}}
\end{table}

\section{Conclusion}
We introduced \emph{CODaC}, a framework for joint camera and object motion control and reference-guided video object insertion using sparse 3D trajectories.
By transforming these trajectories into camera-aware spatial prompts, CODaC enables precise motion control without prescribing detailed object geometry or articulation.
Our results demonstrate that users can specify \emph{where} objects should move in 3D, leaving \emph{how} they move and appear to the generative model.
There exist some artifacts in the generated videos, partly reflecting the capabilities of the pretrained video generator and stronger backbones may improve realism.

\section{Acknowledgements}
This work was supported in part by ONR grants N00014-23-1-2526 and N00014-27-1-2085. 
We also acknowledge support from the Ronald L. Graham Chair and the UC San Diego Center for Visual Computing. 
We thank NVIDIA for GPU gifts.
Ramamoorthi acknowledges a part-time appointment at NVIDIA.
We additionally thank NVIDIA Brev for providing compute credits and acknowledge support from the Modal Academic Grant, which supported initial experiments in data annotation and model training.

%% file: secs_arxiv/X_suppl_arxiv.tex
\clearpage
\appendix

\setcounter{figure}{7}
\setcounter{table}{4}

\begin{figure*}[t]
\centering
\includegraphics[width=0.99\linewidth]{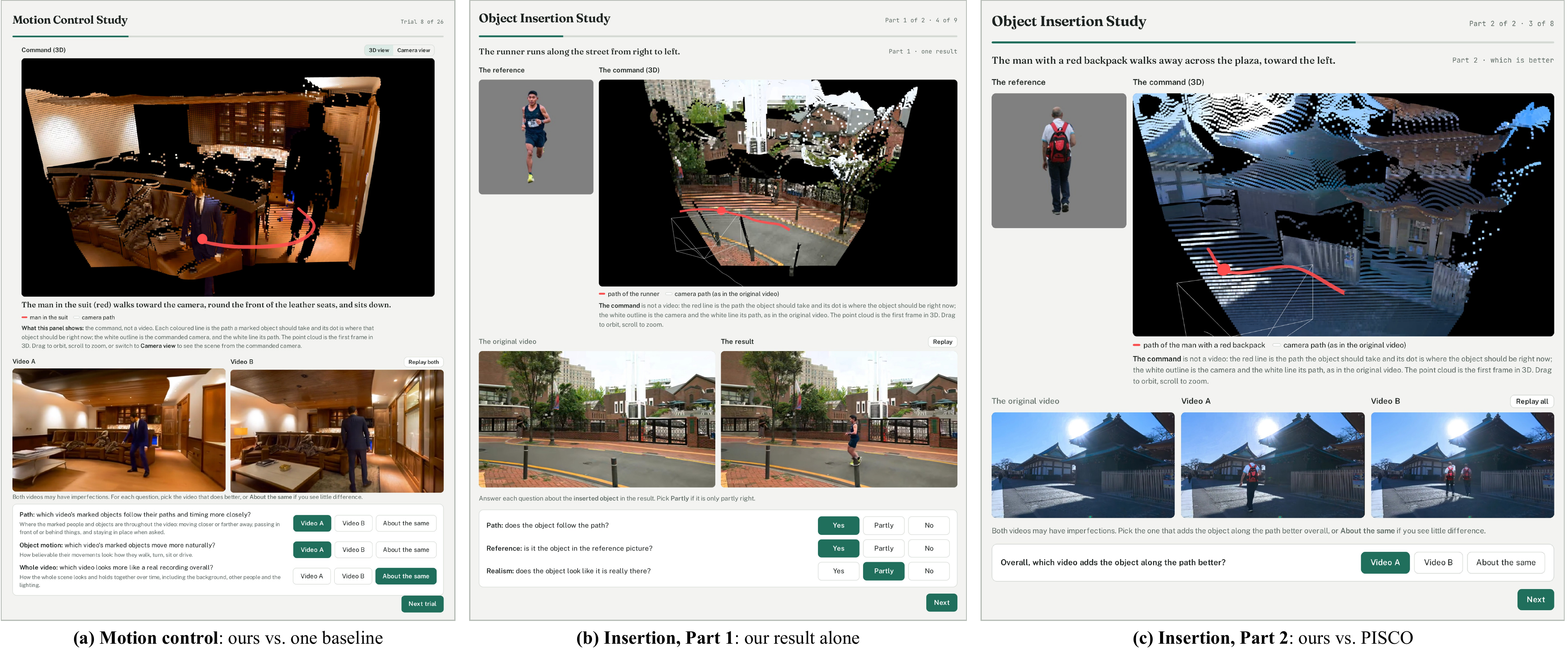}
\caption{
(a) Motion control: participants compare CODaC against a baseline on trajectory adherence, object motion naturalness, and overall realism.
(b) Insertion, Part 1: participants rate CODaC's trajectory adherence, reference fidelity, and realism.
(c) Insertion, Part 2: participants compare CODaC against PISCO on how well the object is inserted along the specified path.
All evaluations display the specified 3D controls.
Pairwise comparisons use randomized video ordering and allow ties.
}
\label{fig:userstudy}
\end{figure*}

\begin{figure*}[t]
\centering
\includegraphics[width=0.99\linewidth]{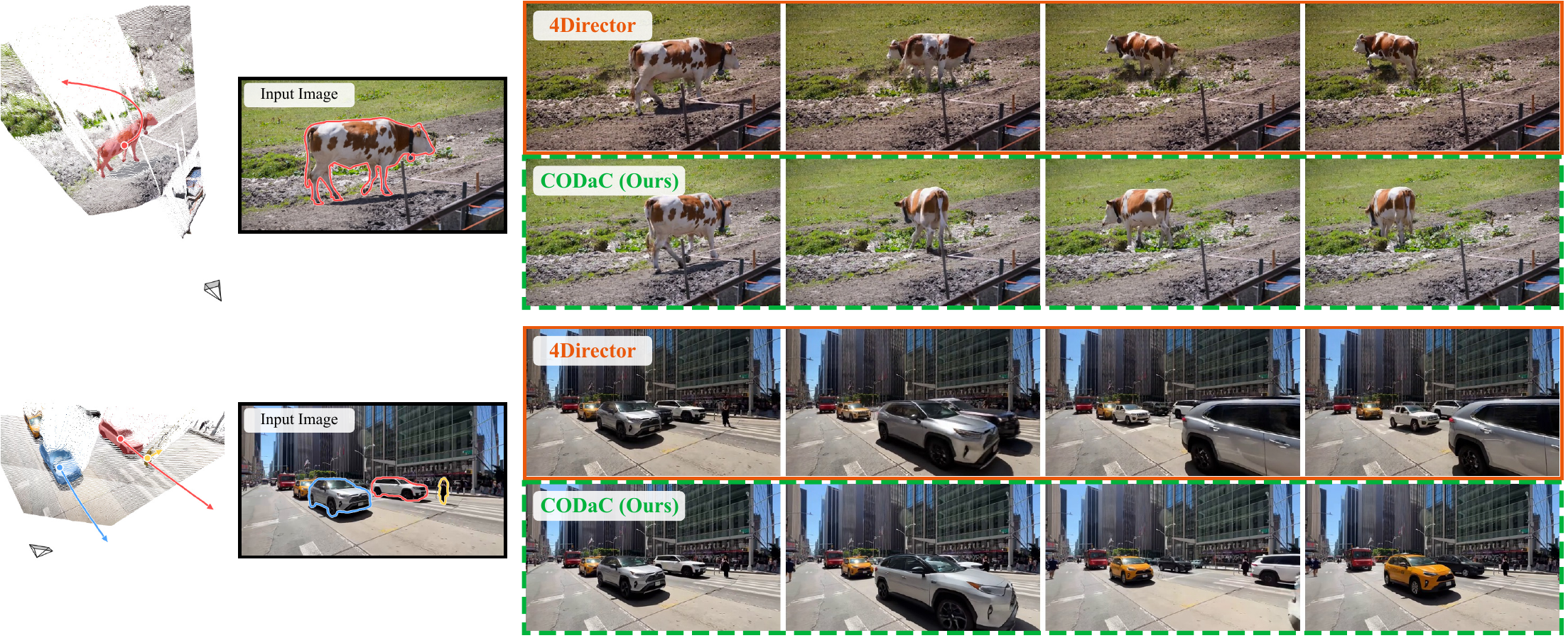}
\caption{
Top: the cow is instructed to turn around.
CODaC synthesizes a natural turning motion, while 4Director deforms and duplicates the cow.
Bottom: the white SUV is instructed to drive forward through the scene. 
4Director leaves the target SUV nearly static, spawns an additional vehicle behind it, and produces unnatural motion for other cars, whereas CODaC follows the intended vehicle motion while preserving the surrounding traffic.
These examples illustrate that explicit geometric conditioning can be brittle, whereas CODaC's sparse motion cues allow the video model to synthesize motion more naturally.
}
\label{fig:4director}
\end{figure*}

\begin{figure*}[t]
\centering
\includegraphics[width=0.99\linewidth]{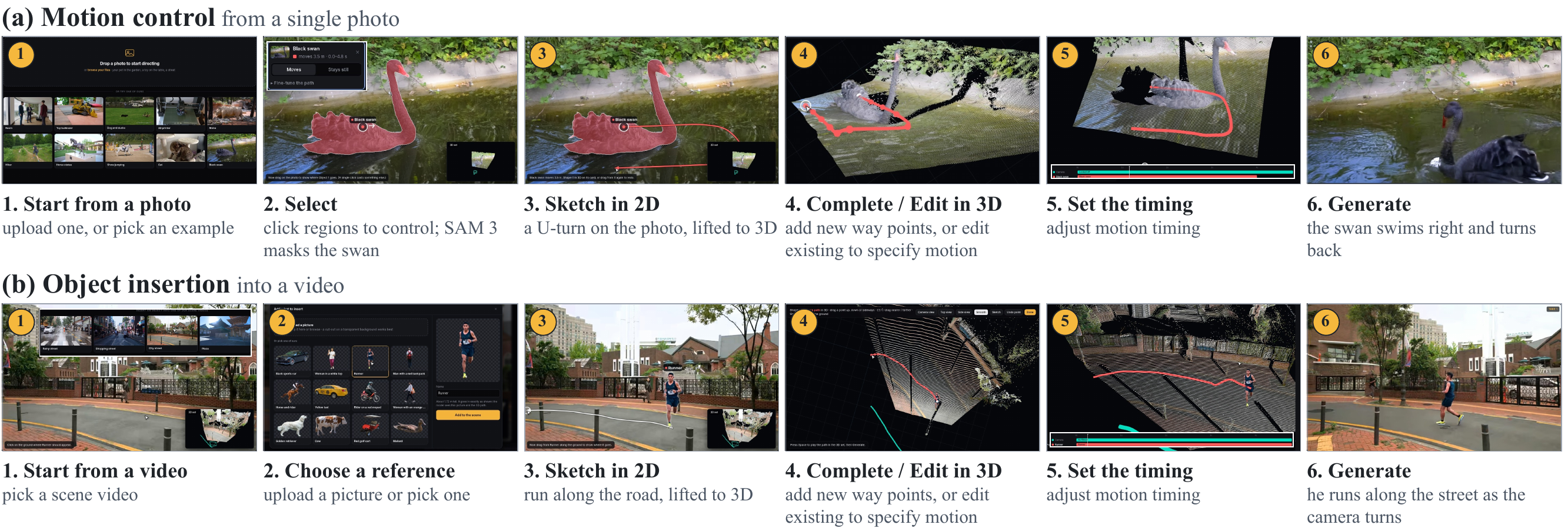}
\caption{
(a) Camera and object motion control from a single image: users select objects, sketch 2D trajectories, refine them in 3D, and adjust their timing before generation.
(b) Reference-guided object insertion: users select a scene video and reference object, then specify the insertion trajectory through the same workflow.
In both tasks, 2D strokes are lifted into 3D using estimated scene depth~\cite{wang2026moge}.
}
\label{fig:toolkit}

\includegraphics[width=0.99\linewidth]{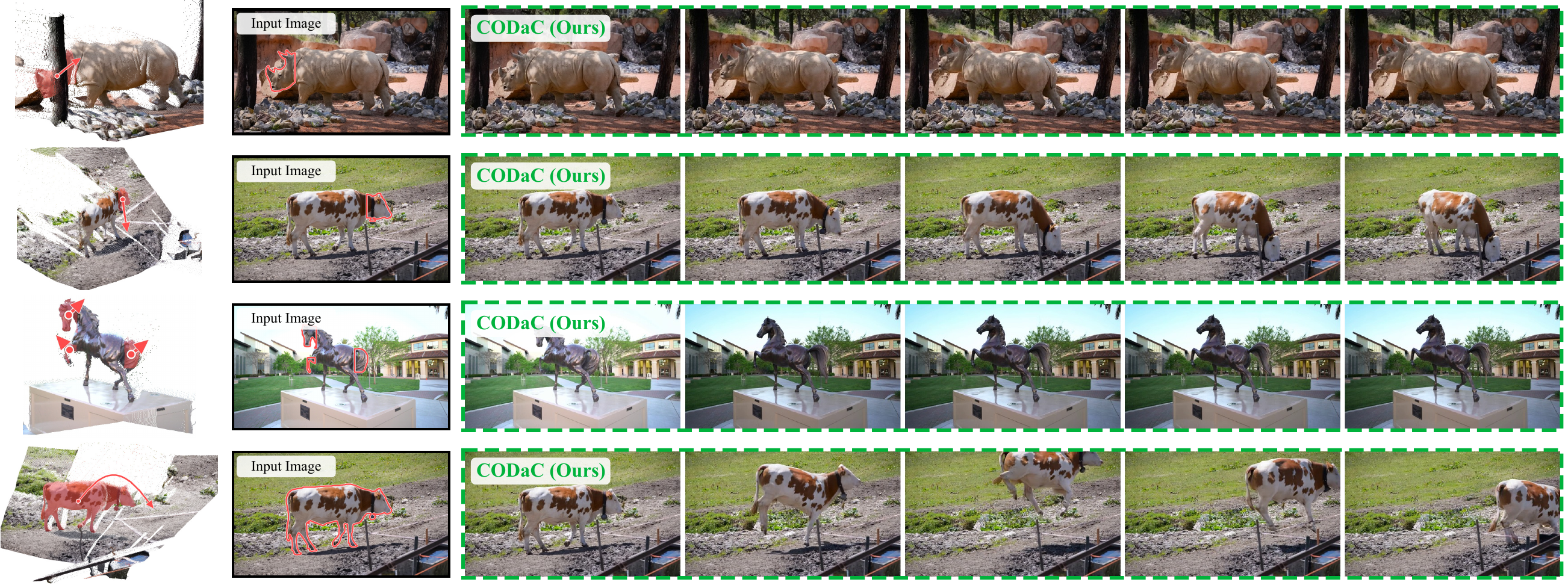}
\caption{
From top to bottom: moving an rhino's head, lowering a cow's head, controlling multiple parts of a horse, and making a cow leap.
CODaC synthesizes both fine-grained articulation and complex whole-body motion without explicit supervision for these behaviors.
}
\label{fig:interesting}
\end{figure*}

\section{User Studies}

We conduct two web-based perceptual studies to evaluate camera and object motion control and reference-guided video object insertion. 
Both studies are self-contained, beginning with task instructions and an illustrative example to familiarize participants with the 3D controls and evaluation procedure, without requiring external guidance.
We describe the study protocols below.

\paragraph{Camera and Object Motion Control. }
We manually design 28 motion control examples using scenes from the benchmark dataset Sec. 4.2.
Each example specifies a camera trajectory and the desired motion of one or two or three different objects using our interactive 3D interface Sec.~\ref{sec:toolkit} (see suppl. video).
The trajectories are constructed without inspecting generated results, reflecting how users would specify motion independently of the model's output.
Unlike the quantitative benchmark, the specified motion may differ substantially from the original videos.
The examples cover diverse scenarios, including objects moving toward or away from the camera, passing behind other objects, remaining stationary as the camera moves, and following trajectories that contradict the motion implied by the input image.

Each trial presents the specified motion in an interactive 3D viewer alongside two generated videos, one from \emph{CODaC} and one from a baseline.
The viewer displays the scene point cloud, object trajectories, and camera path, allowing participants to inspect the intended motion.
Videos play synchronously, with randomized presentation order.
Participants compare the videos on three criteria: (i) how closely the marked objects follow their specified paths and timing, (ii) how naturally the objects move, and (iii) the overall realism of the video.
Each question offers ``Video A'', ``Video B'', or ``About the same''.
We summarize results in Tab. 2 of the main paper and visualize what the user sees in Fig. ~\ref{fig:userstudy}.

\paragraph{Reference-Guided Video Object Insertion}
We construct another 17 insertion examples using the held-out benchmark.
Each example consists of an input scene video, a reference object image, and a 3D trajectory drawn using our interactive interface~\ref{sec:toolkit} (see suppl. video).
The examples cover diverse scenes and object motions, including objects moving towards or away from the camera, turning, and following complex trajectories through the scene.

We conduct a two part user study.
Each trial displays the reference image, original scene video, and specified trajectory in an interactive 3D viewer, alongside the generated results.
In the first part, participants independently rate \emph{CODaC}'s trajectory adherence, reference fidelity, and realism using ``Yes'', ``Partly'', or ``No''.
In the second part, participants compare \emph{CODaC} against PISCO, selecting which video better inserts the object along the specified path, with an additional ``About the same'' option.
The two parts use separate examples for each participant to avoid evaluating the same result twice.
Videos play synchronously, with randomized A/B placement in pairwise comparisons.
We report single-video ratings and pairwise preferences excluding ties in Tab. 3 of the main paper and visualize what the user sees in Fig. ~\ref{fig:userstudy}.

\section{Discussion with Related Methods}
In this section, we highlight differences between \emph{CODaC} and our 3D baselines, VerseCrafter~\cite{zheng2026versecrafter} and SymphoMotion~\cite{zhang2026symphomotion}.
Both render geometric guidance from reconstructed first frame scene geometry under the specified camera motion, potentially constraining natural scene dynamics.
They also employ more elaborate object controls: VerseCrafter uses 3D Gaussians specifying object extent and orientation, while SymphoMotion combines 3D trajectories, projected bounding boxes, and object-specific text prompts.
In contrast, \emph{CODaC} requires only a single 3D stroke per object, leaving its appearance and detailed motion to the generative model.

In our comparisons, these baselines often produce plausible motion when the specified trajectories agree with the motion suggested by the input frame, but struggle when they differ substantially.
This is undesirable for controllable generation, where user-specified trajectories should be followed faithfully.
Despite its simpler conditioning, \emph{CODaC} achieves lower trajectory errors (Tab. 1) and stronger user preferences (Tab. 2), as further illustrated in Fig. 6 and our supplementary comparisons.

\paragraph{\textbf{Concurrent Work.}}
GenCine~\cite{zhang2026generative} and 4Director~\cite{cao20264director}, both released on arXiv on October 1, 2026, also explore 3D camera and object control.
GenCine uses locally rigid 3D motion handles to construct spatial correspondence maps, while 4Director reconstructs object meshes and renders their prescribed rigid motion as depth maps.
Both additionally employ text conditioning.
These approaches further illustrate the use of explicit geometric representations, whereas \emph{CODaC} guides generation through sparse positional cues without requiring object geometry or orientation.
GenCine provides only limited inference code for preprocessed inputs, preventing direct evaluation on our custom trajectories.
We provide a qualitative comparison with 4Director in Fig.~\ref{fig:4director}, where \emph{CODaC} follows the specified motion more faithfully, while 4Director exhibits object duplication, deformation, and inconsistent vehicle motion.

Importantly, this simpler formulation also extends to reference-guided video object insertion, where the inserted object's spatial extent is unknown.
Although 4Director supports reference-guided insertion, it reconstructs and places an object mesh into an input image before video generation.
In contrast, \emph{CODaC} inserts objects directly into existing videos using only a reference image and 3D trajectory, preserving the surrounding scene without requiring explicit object reconstruction.

\paragraph{\textbf{Other Related Approaches.}}
Earlier methods such as ~\cite{Geng_2025_CVPR, wu2024draganything, Zhang_2025_CVPR, Li_2025_ICCV} explore image-conditioned video generation using 2D motion guidance.
We select ATI~\cite{wang2025ati} and Wan-Move~\cite{chu2026wan} as more recent representatives of 2D trajectory based control, with Wan-Move additionally demonstrating improvements over earlier trajectory-embedding strategies.
Other 3D aware image-conditioned approaches use projected motion cues or dense 3D tracking guidance~\cite{xing2025motioncanvas,gu2025diffusion}.
Methods such as~\cite{Shuai_2025_ICCV,wang2025cinemaster,fu20253dtrajmaster} primarily address text-to-video generation, without requiring preservation of a specific input scene.
ObjCtrl-2.5D~\cite{wang2026objctrl} focuses on object motion without independent camera control, while Uni3C~\cite{cao2025uni3c} specializes in joint camera and articulated human motion using explicit body conditions as input.
We prioritize VerseCrafter~\cite{zheng2026versecrafter} and SymphoMotion~\cite{zhang2026symphomotion} as recent 3D-aware baselines addressing joint camera and object control.

\section{Interactive Control Interface}
\label{sec:toolkit}

Fig.~\ref{fig:toolkit} illustrates our interactive interface for specifying camera and object trajectories.
Since directly specifying 3D trajectories can be cumbersome, users first sketch a rough path in the 2D image plane, which is automatically lifted into 3D using estimated scene depth.
The resulting trajectory can then be refined in a reconstructed 3D scene by adding or adjusting waypoints, particularly to specify changes in depth or height that are difficult to express in 2D.
As shown in Fig.~\ref{fig:toolkit}(a), users select objects, sketch and refine their trajectories, adjust motion timing, and generate the controlled video.
Camera motion can be selected from predefined movements or specified through custom trajectories.
For reference-guided insertion (Fig.~\ref{fig:toolkit}(b)), users instead select a scene video and reference image, then follow the same sketching and refinement process while preserving the video's original camera motion.
In both cases, the interface visualizes the specified 3D trajectories before generation, allowing users to inspect the controls provided to the model.
We also provide videos that showcase this process.

\section{Ablations}
\label{sec:ablations}

We ablate on several of our key design choices for camera control, object motion control and reference-guided video object insertion.
For each ablation, we train a model with the specified design choice for 5K training steps on their respective data subsets. 

\paragraph{\textbf{Camera Control.}}
A simpler alternative to Plucker rays is encoding camera poses and intrinsics as 13-dimensional tokens (Pose tokens in Tab. 4).
Unlike these global tokens, Plucker rays provide pixel-aligned viewing geometry, improving camera rotation error from $3.11^\circ$ to $1.71^\circ$.
However, Plucker rays do not capture scene depth, which is needed to determine how different parts of the scene move under camera translation.
Adding first-frame depth $D_0$ provides this geometric context, improving translation error from $5.29\%$ to $4.27\%$.
Applying classifier-free guidance ($w=3$) reduces rotation error from $2.30^\circ$ to $1.56^\circ$ and translation error by 40\% on challenging camera trajectories.

\paragraph{\textbf{Object Motion Control.}}
A simple approach is to keep the Gaussian at the object's initial location while encoding its changing 3D position $\vx_t$ (Fixed $G_0\vx_t$ in Tab. 4).
However, this requires the model to infer the object's desired image location from 3D coordinates alone.
Instead, projecting the Gaussian $G_t$ into each target camera view provides spatially aligned guidance, reducing object trajectory error from $15.2\%$ to $7.4\%$.
Adding Gaussian-weighted 3D positions $G_t\vx_t$ further improves trajectory accuracy by providing explicit 3D information beyond the projected image location.
Finally, applying classifier-free guidance ($w=3$) reduces object trajectory error to $5.4\%$.

\paragraph{\textbf{Reference-Guided Object Insertion.}}
We evaluate insertion accuracy using centroid error (pixel distance between object mask centers) and mask IoU (overlap between generated and ground-truth object masks), computed using SAM3.
A simple approach is to condition the generator on the object's 3D position $\vx_t$ alone ($\vx_t$ only in Tab. 4).
However, these coordinates do not explicitly indicate where the object should appear in the image.
Using projected positional offsets $\gamma(\Delta_t)$ and depth $\log z_t$ instead provides spatially aligned guidance, reducing centroid error from $10.5$ to $6.8$ pixels.
Adding the absolute 3D position $\vx_t$ further improves placement accuracy to $5.7$ pixels.
Finally, conditioning on first-frame scene depth $D_0$ provides geometric context for object placement, reducing centroid error to $4.8$ pixels and improving mask IoU from $0.62$ to $0.64$.

\paragraph{\textbf{Additional Design Choices.}}
We further investigate conditioning injection and staged training.
Restricting Plucker ray injection to the input layer, rather than multiple transformer layers, increases camera rotation error from $2.30^\circ$ to $3.79^\circ$ and translation error from $4.27\%$ to $6.42\%$, highlighting the benefit of deeper spatial conditioning.
For joint camera and object control, initializing from a camera-control checkpoint reduces object trajectory error from $9.7\%$ to $6.9\%$ and camera rotation error from $2.47^\circ$ to $0.74^\circ$, compared to training both controls jointly from scratch.
This suggests that learning camera control first provides a useful initialization for joint camera and object control.

\section{Interesting Examples}
\label{sec:interesting}

While \emph{CODaC} primarily controls objects using a single 3D stroke, its spatial conditioning can also enable fine-grained motion.
As shown in Fig.~\ref{fig:interesting}, we demonstrate localized articulation, such as moving a rhinos's head or a cow's head, as well as controlling multiple parts of a horse simultaneously, despite not explicitly training for part-level control.
We also demonstrate complex whole-body motion, such as a cow leaping into the air.
These examples illustrate how sparse spatial guidance can leverage the generative model's learned motion priors to synthesize complex dynamics.

%% file: secs_arxiv/X_suppl_figs.tex
\begin{figure*}[t]
\centering
\includegraphics[width=0.99\linewidth]{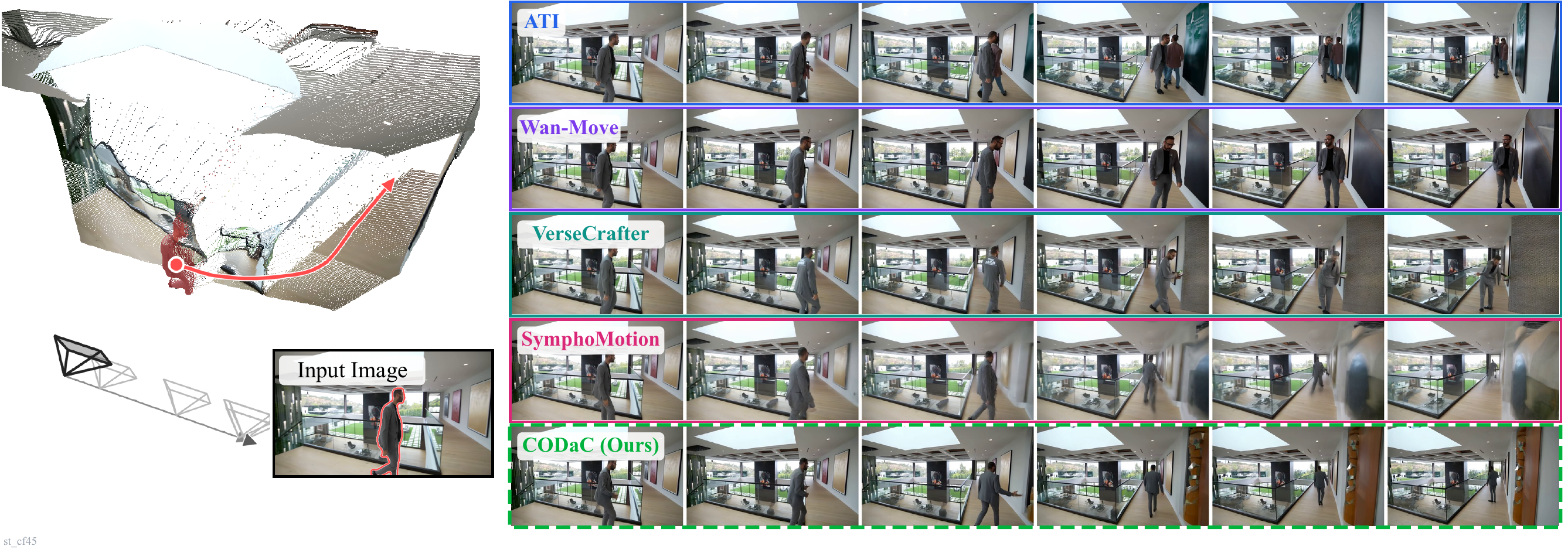}
\caption{
The man walks right before turning away, while the camera tracks right.
ATI introduces an additional person, Wan-Move and VerseCrafter turn him toward the camera, and SymphoMotion shows smearing.
CODaC follows the turn and continues along the balcony.
}
\label{fig:motion_control_suppl1}
\end{figure*}

\begin{figure*}[t]
\centering
\includegraphics[width=0.99\linewidth]{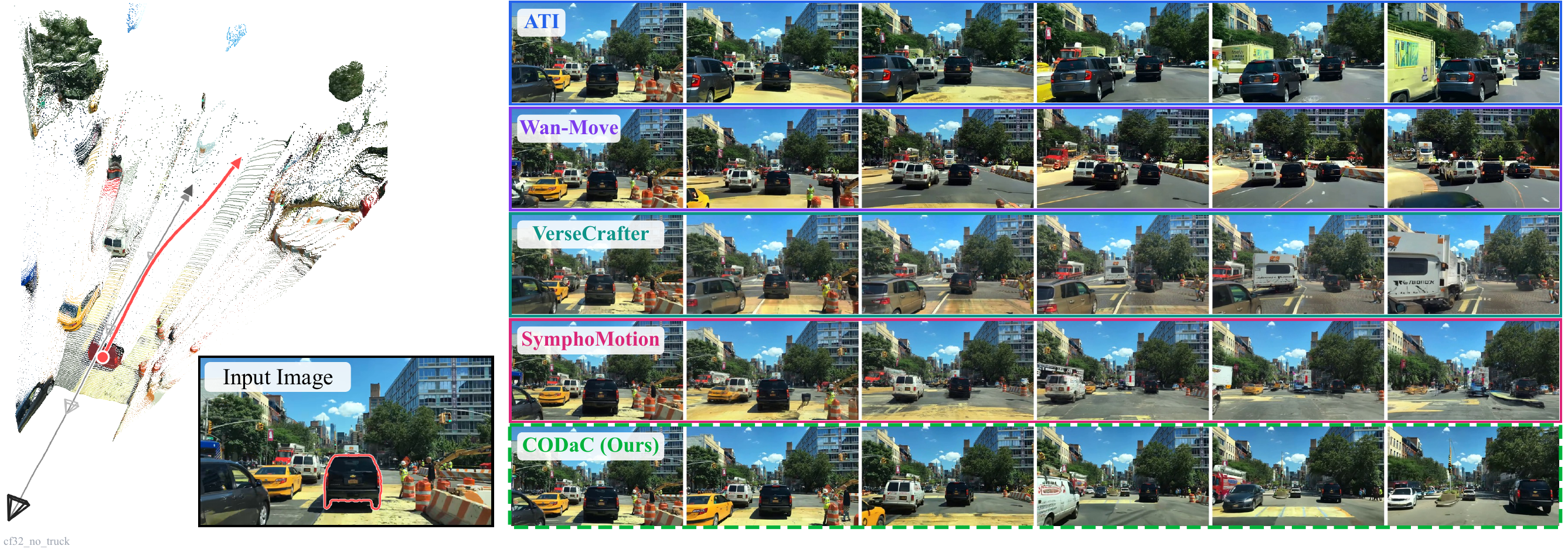}
\caption{
The black SUV drives through the intersection and veers right while the camera continues straight.
ATI fails to reproduce the SUV's turn, Wan-Move instead turns the camera, and the 3D baselines introduce sliding or scene distortions.
CODaC independently follows the specified camera and vehicle trajectories.
}
\label{fig:motion_control_suppl2}
\end{figure*}

\begin{figure*}[t]
\centering
\includegraphics[width=0.99\linewidth]{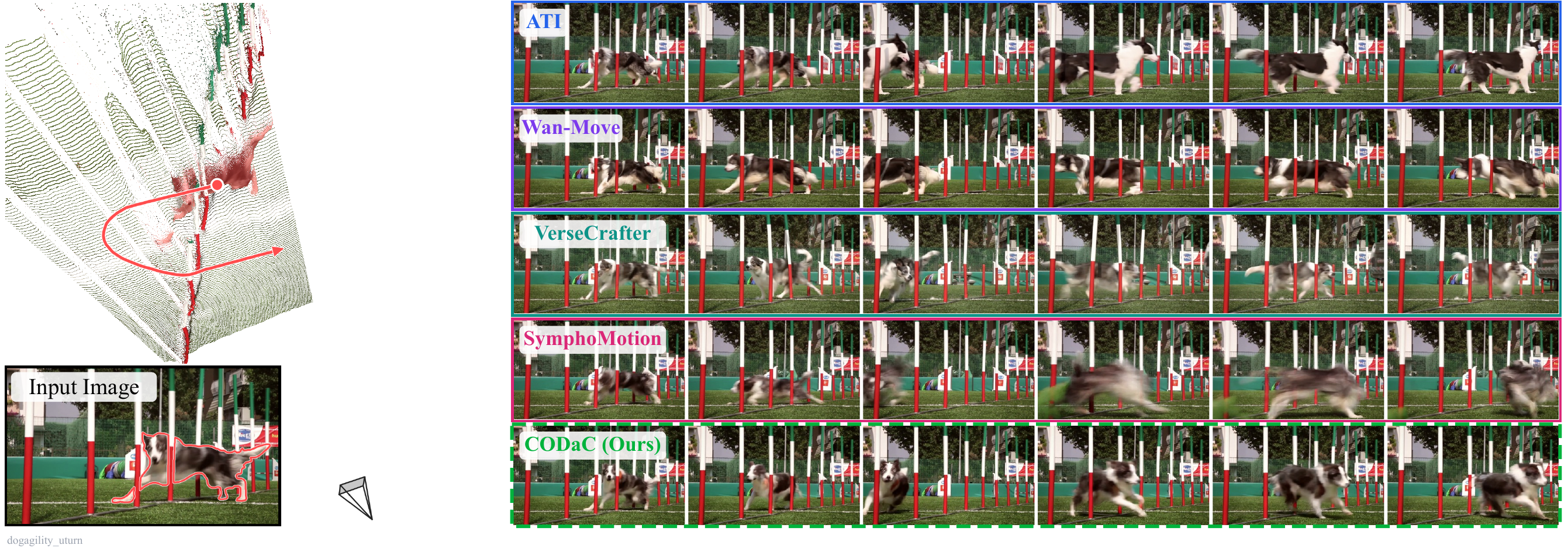}
\caption{
The dog runs left through the weave poles, then turns back right, skipping one pole gap.
Wan-Move slides backward without turning, ATI and SymphoMotion distort the dog, while VerseCrafter deforms the surrounding poles.
CODaC follows the intended U-turn and returns through the correct gap.
}
\label{fig:motion_control_suppl3}
\end{figure*}

\begin{figure*}[t]
\centering
\includegraphics[width=0.99\linewidth]{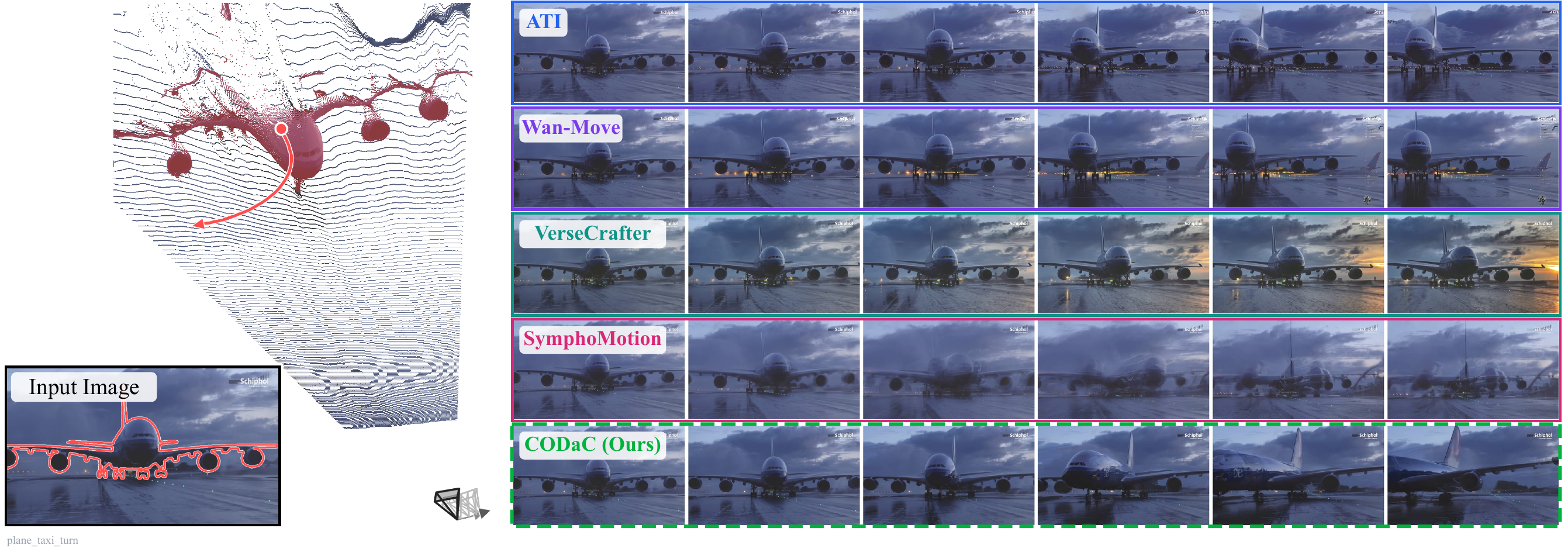}
\caption{
The airplane moves toward the stationary camera before turning left.
ATI and Wan-Move largely translate the airplane without correctly rotating it, VerseCrafter fails to reproduce the turn, and SymphoMotion introduces severe deformation.
CODaC synthesizes the turn while preserving the airplane's appearance.
}
\label{fig:motion_control_suppl4}
\end{figure*}

\begin{figure*}[t]
\centering
\includegraphics[width=0.99\linewidth]{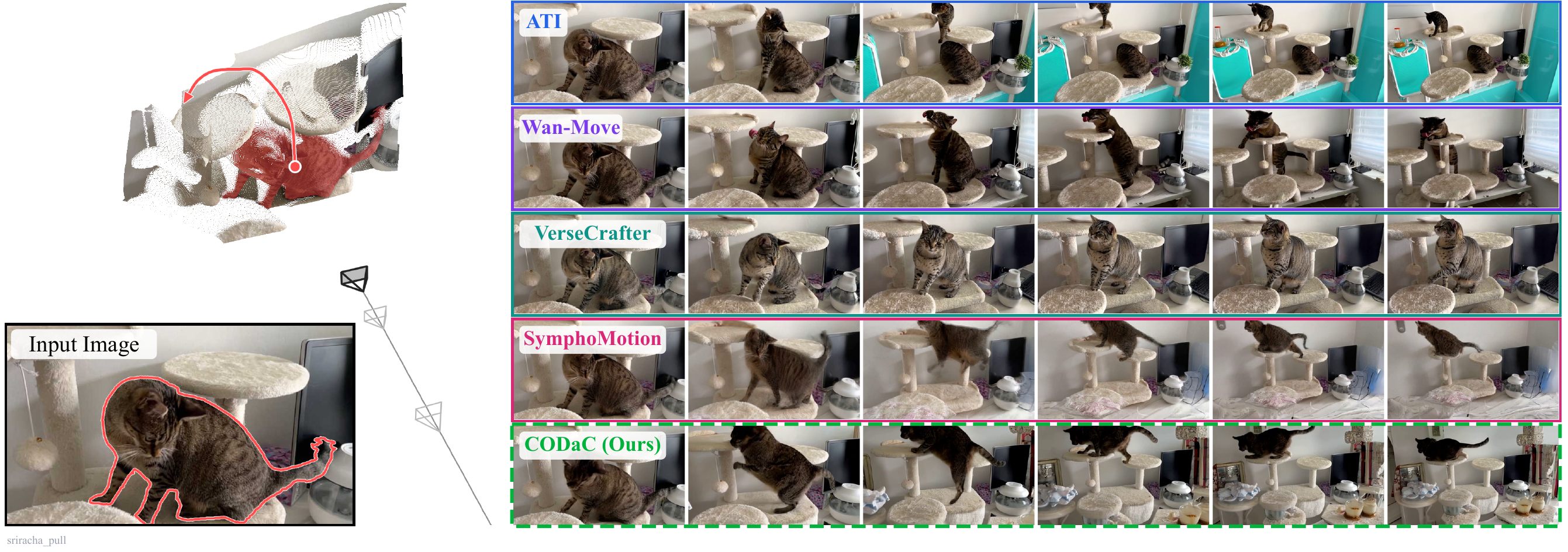}
\caption{
The cat jumps from a lower to an upper perch as the camera pulls back.
ATI duplicates the cat, Wan-Move stretches it through the perch, VerseCrafter fails to reproduce the jump, and SymphoMotion makes the cat fly.
CODaC generates the jump with coherent articulation.
}
\label{fig:motion_control_suppl5}
\end{figure*}

\begin{figure*}[t]
\centering
\includegraphics[width=0.99\linewidth]{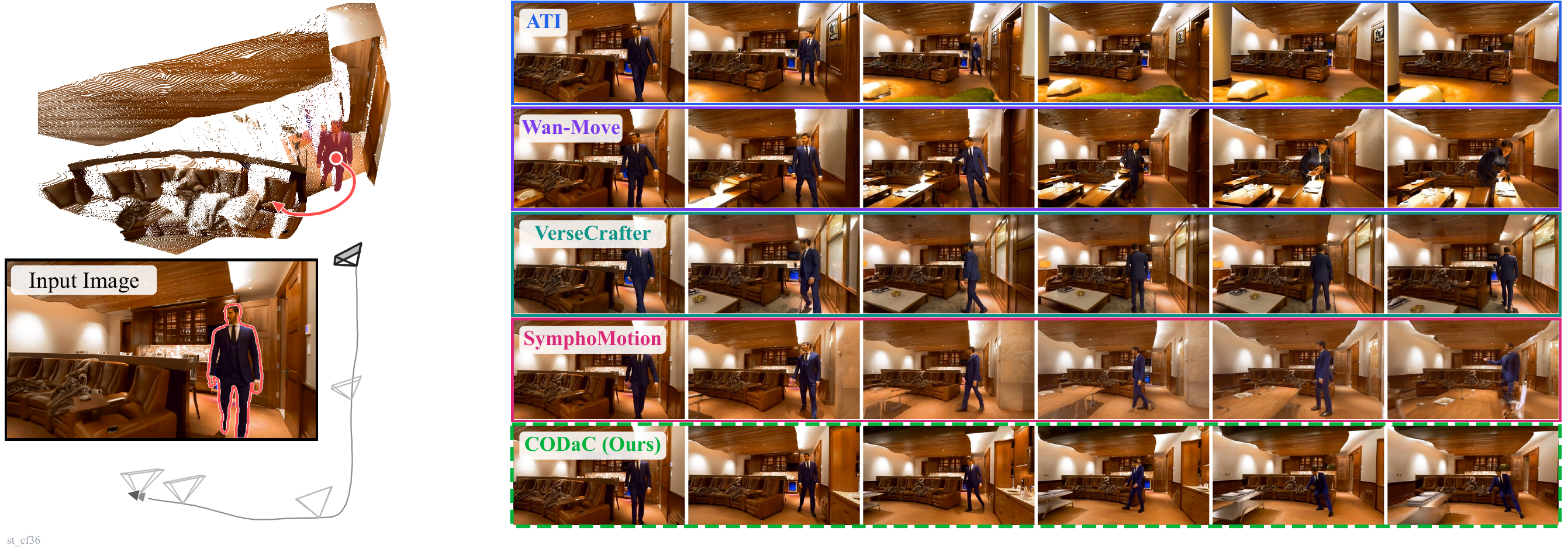}
\caption{
The man turns left toward an armchair while the camera pulls back.
ATI and VerseCrafter direct him toward the bar, while Wan-Move and SymphoMotion move him toward an unrelated table.
CODaC follows the specified path toward the armchair.
}
\label{fig:motion_control_suppl6}
\end{figure*}

\begin{figure*}[t]
\centering
\includegraphics[width=0.99\linewidth]{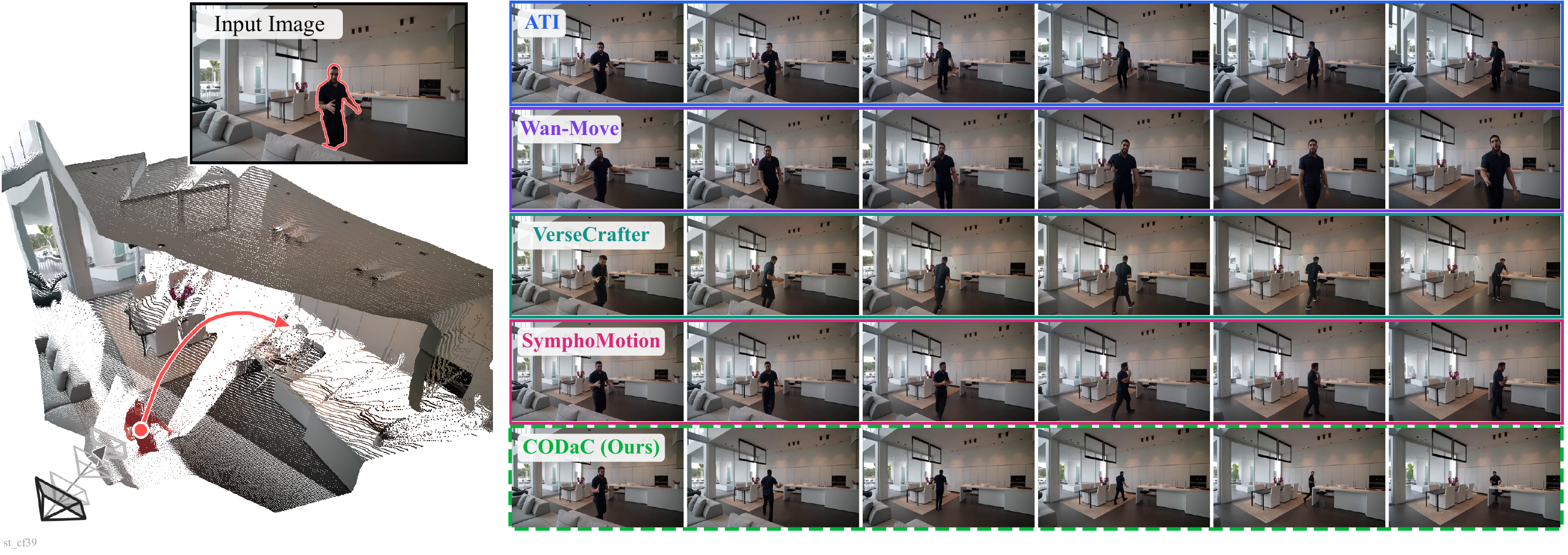}
\caption{
The man walks toward the back of the room and around the kitchen island as the camera moves forward.
ATI and Wan-Move produce incorrect motion in depth, while VerseCrafter and SymphoMotion leave the man in front of the island.
CODaC follows the curved path behind the island.
}
\label{fig:motion_control_suppl7}
\end{figure*}

\begin{figure*}[t]
\centering
\includegraphics[width=0.99\linewidth]{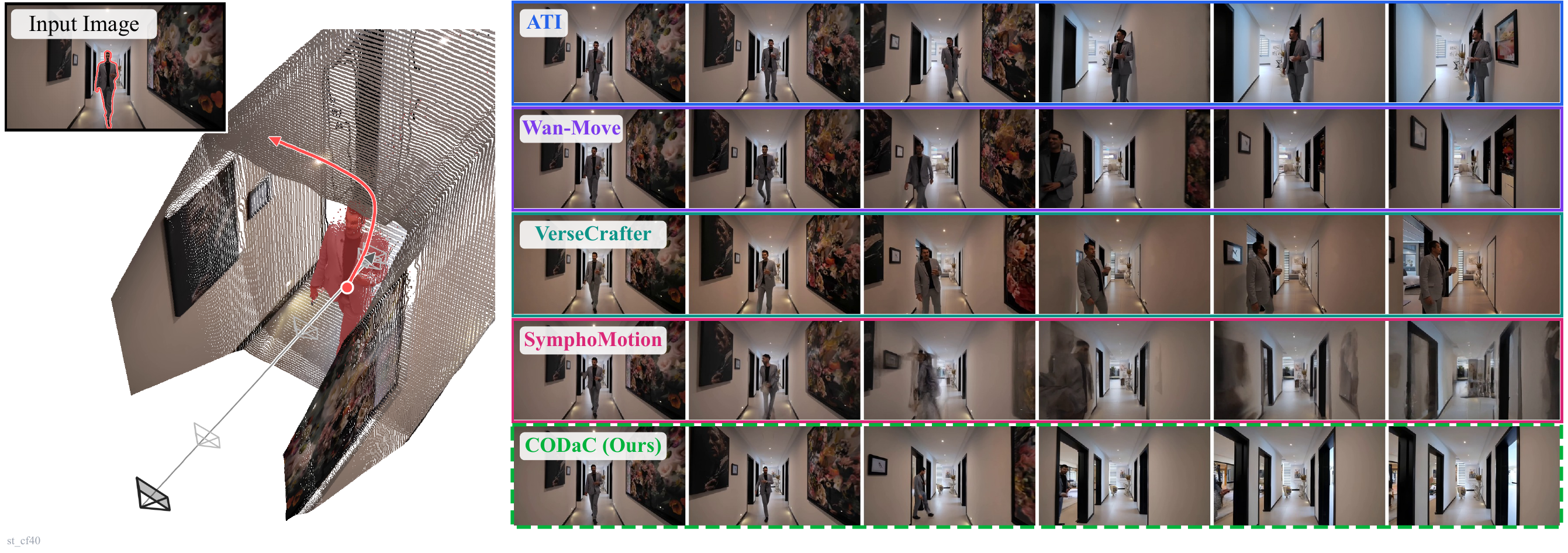}
\caption{
The man walks down the hallway and turns left into a doorway as the camera advances.
ATI and VerseCrafter miss the doorway, Wan-Move moves the man toward the camera, and SymphoMotion introduces severe smearing.
CODaC follows the intended turn into the doorway.
}
\label{fig:motion_control_suppl8}
\end{figure*}

\begin{figure*}[t]
\centering
\includegraphics[width=0.99\linewidth]{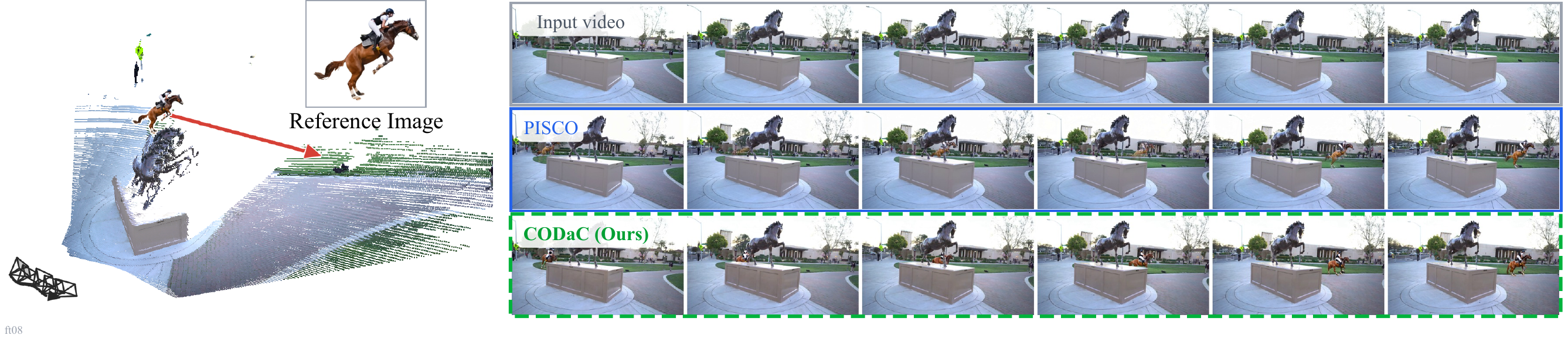}
\caption{
CODaC inserts the horse and rider along the specified trajectory, synthesizing natural galloping motion and articulation.
PISCO largely retains the reference pose, failing to reproduce the horse's changing motion.
}
\label{fig:insertion_supp1}

\end{figure*}

\begin{figure*}[t]
\centering

\includegraphics[width=0.99\linewidth]{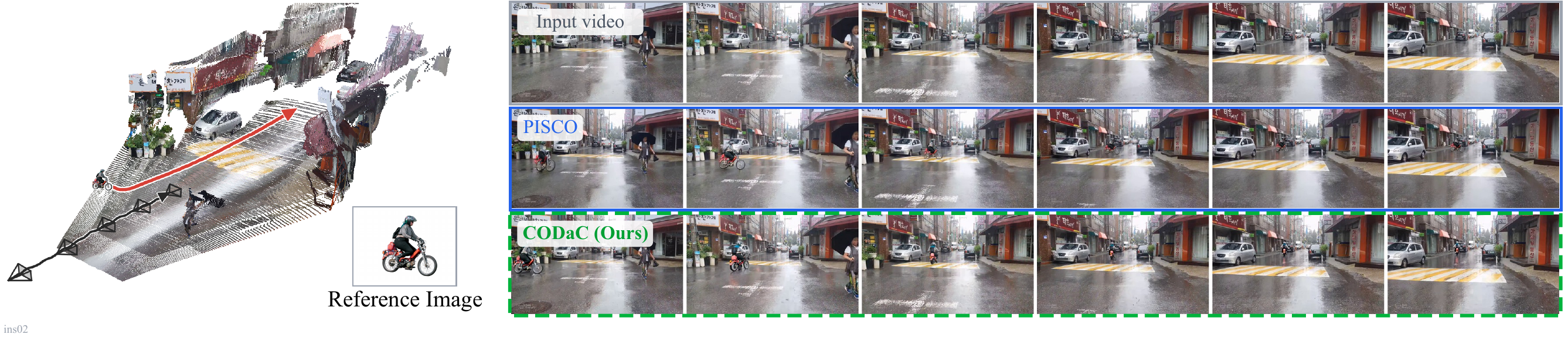}
\caption{
CODaC inserts a lady on a moped along the specified 3D trajectory, with its apparent size decreasing as it moves away.
}
\label{fig:insertion_supp3}

\includegraphics[width=0.99\linewidth]{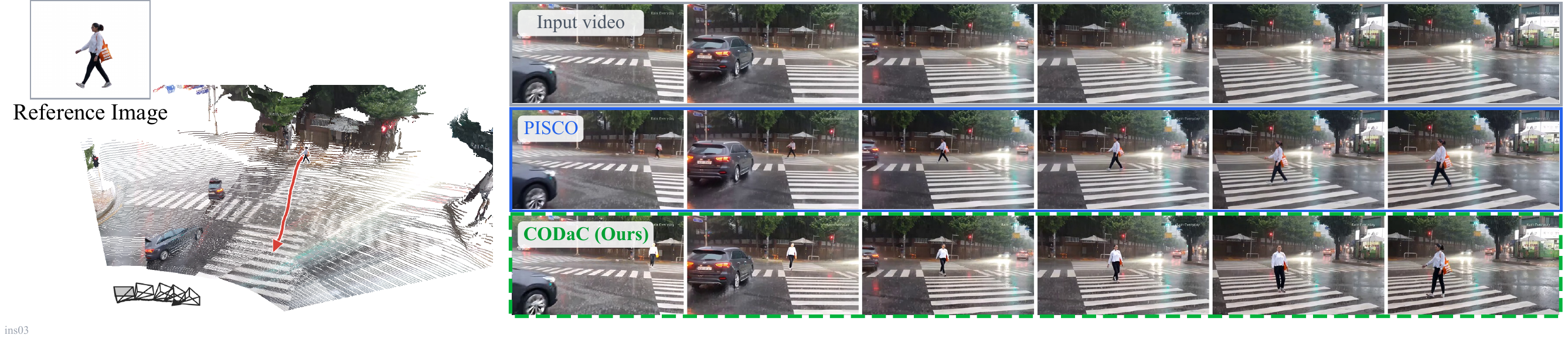}
\caption{
CODaC inserts the woman along the trajectory, adapting her orientation and size as she approaches the camera.
PISCO naively places the woman without moving naturally.
}
\label{fig:insertion_supp4}

\includegraphics[width=0.99\linewidth]{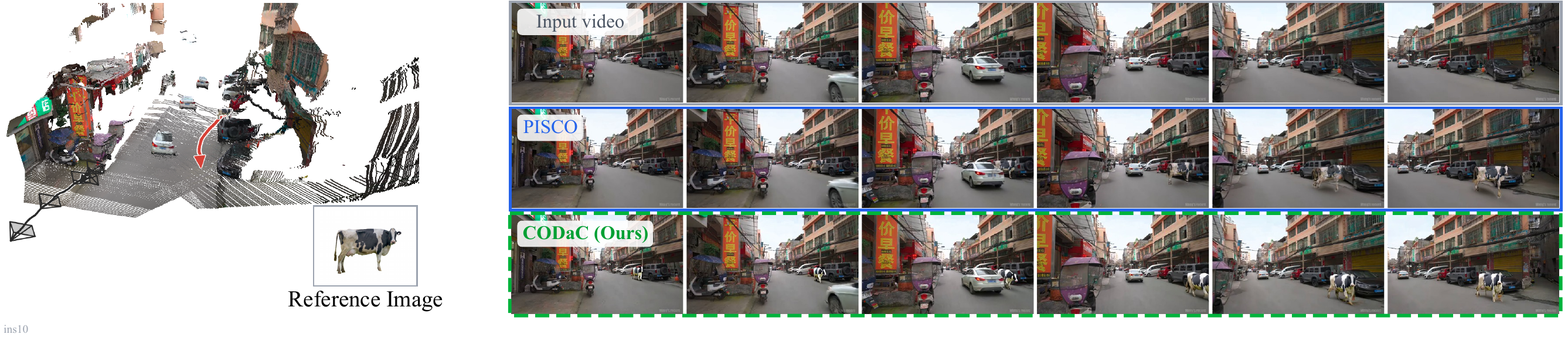}
\caption{
CODaC synthesizes a coherent cow walking along the specified trajectory while preserving the surrounding scene.
}
\label{fig:insertion_supp5}

\includegraphics[width=0.99\linewidth]{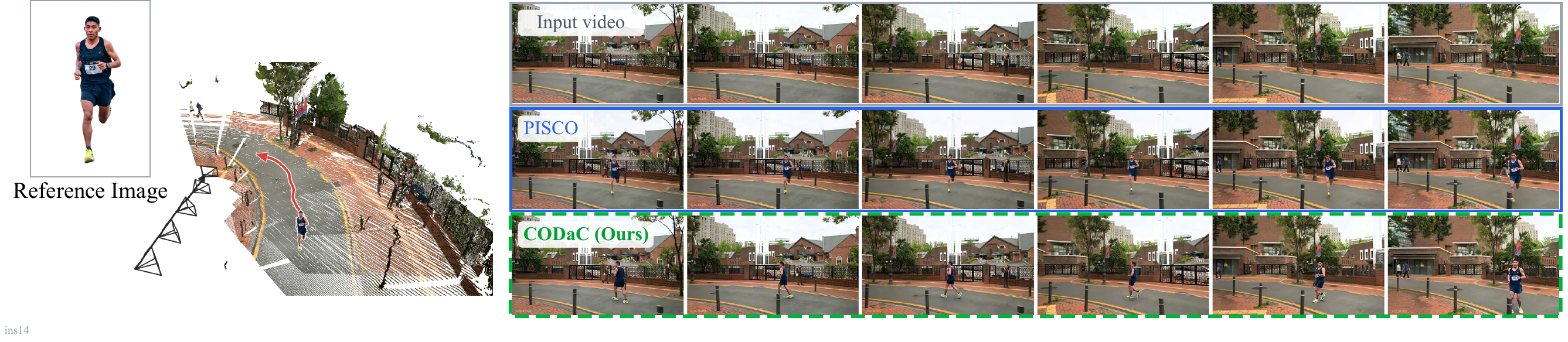}
\caption{
CODaC inserts the runner along the specified path, synthesizing natural running motion and changing articulation.
}
\label{fig:insertion_supp6}
\end{figure*}